%% file: main.tex
\documentclass{article}

\usepackage{microtype}
\usepackage{graphicx}
\usepackage{subcaption}
\usepackage{booktabs}
\usepackage{multirow}
\usepackage[table]{xcolor}
\definecolor{oursrow}{HTML}{F1F5F9}
\definecolor{oursbest}{HTML}{ECFDF5}

\usepackage{hyperref}

\usepackage[preprint]{icml2027}
\makeatletter
\renewcommand{\ICML@preprint}{\textit{Preprint.}}
\makeatother

\usepackage{amsmath}
\usepackage{amssymb}
\usepackage{amsthm}

\theoremstyle{plain}
\newtheorem{theorem}{Theorem}[section]
\newtheorem{proposition}[theorem]{Proposition}

\newtheorem{corollary}[theorem]{Corollary}
\theoremstyle{definition}
\newtheorem{definition}[theorem]{Definition}

\theoremstyle{remark}
\newtheorem{remark}[theorem]{Remark}

\icmltitlerunning{V2X-NeSy: Learning What Not to Transmit in Cooperative 3D Perception}

\hypersetup{pdfauthor={Hu Xu, Jianfeng Xu}}

\begin{document}

\twocolumn[
  \icmltitle{V2X-NeSy: Learning What Not to Transmit \\
             in Cooperative 3D Perception}

  \begin{icmlauthorlist}
    \icmlauthor{Hu Xu}{cs}
    \icmlauthor{Jianfeng Xu}{law}
  \end{icmlauthorlist}

  \icmlaffiliation{cs}{School of Computer Science, Shanghai Jiao Tong University}
  \icmlaffiliation{law}{School of Law, China Institute for Smart Justice, School of Computer Science, Shanghai Jiaotong University}
  \icmlcorrespondingauthor{Hu Xu}{xuhu6736@sjtu.edu.cn}
  \icmlcorrespondingauthor{Jianfeng Xu}{xujf@sjtu.edu.cn}

  \icmlkeywords{Cooperative Perception, V2X, Neuro-Symbolic Learning, Rate-Distortion Theory, 3D Object Detection}

  \vskip 0.3in
]

\printAffiliationsAndNotice{}

\begin{abstract}
Cooperative 3D perception lets vehicles and roadside units see through occlusions, yet sharing dense, sparse, or codebook feature maps wastes bandwidth on receiver-visible regions, blurs moving objects under delay and pose drift, and breaks under wireless packet loss. We propose V2X-NeSy, a differentiable neuro-symbolic framework that transmits only an ego-conditioned irredundant core of physical object propositions with optional compact residual tokens. Using a lightweight periodic ego beacon, collaborators locally align delayed and pose-drifted detections, prune ego-derivable and duplicate objects via annealed soft deductive closure, and splat surviving core objects onto the ego bird's-eye-view grid without spatial bitmaps. Across V2XSet and real-world heterogeneous DAIR-V2X-C against nine end-to-end baseline families, V2X-NeSy raises three-seed noisy AP@0.7 by 2.58 points over peak CoAlign-8x (68.51\% vs.\ 65.93\%) at 323-fold lower bandwidth, leads by 17.65 points under 5\% packet erasure, and matches uncompressed 14.1 MiB dense fusion on ideal channels.
\end{abstract}

\input{sections/intro}
\input{sections/background_theory}
\input{sections/method}
\input{sections/experiments}
\input{sections/related_work}
\input{sections/conclusion}

\bibliography{references}
\bibliographystyle{icml2027}

\newpage
\input{sections/appendix}

\end{document}

%% file: sections/intro.tex
\section{Introduction}
\label{sec:intro}

\begin{figure*}[t]
  \centering
  \includegraphics[width=0.96\textwidth]{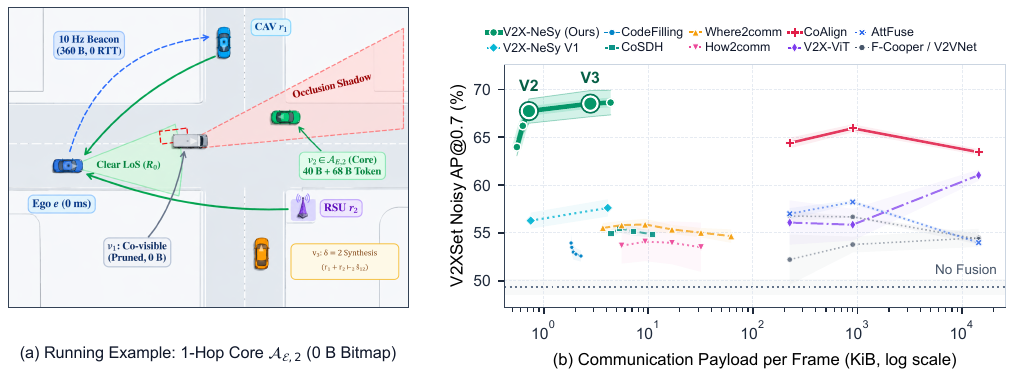}
  \vspace{-2pt}
  \caption{\textbf{Problem motivation and rate--distortion frontier.}
  \textbf{(a)}~Running example: Ego's $360$-B polar fan on $10$~Hz beacons ($0$ RTT) prunes co-visible truck $v_1$ ($0$~B); only blind-spot $v_2$ and complementary $v_3$ ($\delta=2$) enter $\mathcal{A}_{\mathcal{E},2}$ with optional $68$-B INT8 tokens ($0$-B mask).
  \textbf{(b)}~V2XSet Noisy blind test ($100$~ms, $0.2$~m/$0.2^\circ$; $2{,}796$ seqs, $3$-seed $\text{mean}\pm\text{SD}$ across all nine E2E baseline families).}
  \label{fig:teaser}
\end{figure*}

Multi-agent cooperative 3D perception lets connected automated vehicles (CAVs) and roadside units (RSUs) see through occlusions beyond single-sensor line of sight \cite{fcooper2019,v2vnet2020,opv2v2022,dairv2x2022}. Yet sharing raw LiDAR sweeps or dense BEV maps consumes megabytes per frame, saturating $27$~Mbps DSRC and congested 5G-NR-V2X links \cite{arena2019dsrc,v2xvit2022,an2024nrv2x}. A central question is therefore \emph{which remote perceptual evidence is indispensable given what Ego already observes, and how to fuse it under async delays, pose drift, packet erasures, and sensor heterogeneity}.

Existing SOTA cooperative detectors face three bottlenecks over realistic V2X channels:
\textbf{(1)~Deductive redundancy, bitmap floors, and MTU fragility.} Dense feature compression \cite{v2xvit2022,coalign2023,v2xvitv2_2025} splits every agent's message across dozens of $1{,}500$-B wireless datagrams. Sparse and codebook methods \cite{where2comm2022,how2comm2023,codefilling2024,cosdh2025} still pay an $H\times W$ binary mask floor ($1$--$3$~KiB/agent), duplicate co-visible vehicles across senders, and inject delayed ghosts onto ego-resolved objects.
\textbf{(2)~Eulerian smearing vs.\ misalignment.} Binding features to $0.8$--$1.6$~m Eulerian cells smears objects across $2$--$10$~m during $100$--$400$~ms lags; flow compensation \cite{how2comm2023} lacks rigid pose correction, while pose graphs \cite{coalign2023} lack kinematic extrapolation.
\textbf{(3)~Theory--system decoupling and backbone lock-in.} Prior semantic methods lack ego-conditioned deductive guarantees, and codebooks remain locked to homogeneous LiDAR beam densities \cite{heal2024}.

We resolve all three bottlenecks with \textbf{V2X-NeSy}, an end-to-end differentiable \emph{Vehicle-to-Everything Neuro-Symbolic} framework grounded in closure-fidelity rate--distortion theory \cite{xu2026rate}. Replacing Eulerian grid cells with calibrated physical object propositions and body-canonical residual tokens (Figure~\ref{fig:teaser}a), a Neural Proposition Grounder (NPG) predicts calibrated existence, visibility completeness, and $2\times 2$ anisotropic body-frame covariances. Using Ego's $10$~Hz safety beacon ($360$-B polar fan + geometric landmarks), each collaborator first extrapolates causal velocities and performs purely geometric Neural-$\mathrm{SE}(2)$ registration, then applies temperature-annealed soft closure to prune ego-derivable and redundant detections before transmission—recovering an exact irredundant core $\mathcal{A}_{\mathcal{E},2}$ at zero temperature. At reception, surviving generators are inverse-splatted onto Ego's BEV canvas as an $8$-ch symbolic Gaussian field plus optional $68$-B INT8 tokens ($0$-B spatial bitmap). Our contributions are:
\begin{itemize}\setlength{\itemsep}{1pt}\setlength{\parskip}{0pt}\setlength{\topsep}{2pt}
  \item \textbf{Deductive-core rate--distortion formulation (Section~\ref{sec:background}).} We connect calibrated neural confidences with closure-fidelity coding \cite{xu2026rate}, deriving closed-form priority $\mathcal{U}_\delta(s)=\mathbf{1}[s\in\mathcal{A}_{\mathcal{E},\delta}]c(s)|\Delta_\delta(s)|$ (dual to $\lambda$-thresholding for fixed-size tokens) and verifying $0/2{,}666$ monotonicity violations ($75.0\%$ source entropy cut; $28.1\%$ validation wire payload and $\approx 61\%$ remote proposition byte cuts).
  \item \textbf{Lagrangian neuro-symbolic architecture (Section~\ref{sec:method}).} We unify NPG, sender-side causal kinematics with geometric Neural-$\mathrm{SE}(2)$, $2\times 2$ Bayesian set fusion, and zero-bitmap BEV splatting across plug-and-play cross-backbone adapters (\textbf{V1}, $0.48$M params) and end-to-end detectors (\textbf{V2}: $0.61$--$0.72$~KiB; \textbf{V3}: $2.22$--$2.80$~KiB).
  \item \textbf{Blind-test and lossy-channel validation (Section~\ref{sec:experiments}).} Across $4{,}617$ blind-test frames on V2XSet ($3$ seeds) and real DAIR-V2X-C against nine E2E families, \textbf{V3} ($2.80$~KiB) beats peak CoAlign-8x by $+2.58$~pp AP@0.7 at $323\times$ lower rate (CoAlign-32x by $+4.11$~pp at $81\times$, $p=3.05\times 10^{-5}$; $+17.65$~pp at $5\%$ MTU loss), CoSDH by $+13.04$~pp, and CodeFilling by $+15.02$~pp, while matching $14.1$~MiB CoAlign ($71.48\%$ vs.\ $71.36\%$) and beating uncompressed AttFuse/V2X-ViT on ideal channels.
\end{itemize}

%% file: sections/background_theory.tex
\section{Problem Formulation and Deductive-Core Theory}
\label{sec:background}

\begin{figure*}[t]
  \centering
  \includegraphics[width=0.96\textwidth]{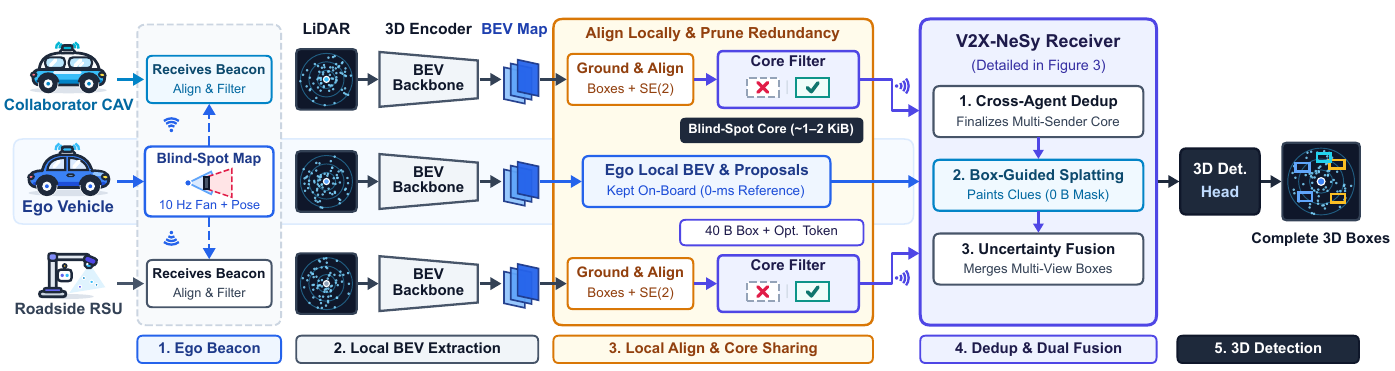}
  \caption{\textbf{System overview of V2X-NeSy.} Guided by Ego's $10$~Hz beacon ($360$-B polar fan + landmarks, $0$ extra RTT), collaborators extract BEV features, ground body-frame propositions, align delay/pose drift before pruning ego-derivable targets, and transmit blind-spot core boxes ($40$~B) plus optional tokens ($68$~B) for deduplication, zero-mask splatting, and dual-stream detection.}
  \label{fig:overview}
\end{figure*}

\subsection{Cooperative 3D Detection and the Eulerian Bottleneck}
\label{sec:bg-setup}

Consider an ego receiver $e$ and in-range collaborators $\mathcal{A}_r$ ($|\mathcal{A}_r|=N_r$, range $R_{\mathrm{com}}=70$~m). At ego timestamp $t_e$, agent $i\in\{e\}\cup\mathcal{A}_r$ acquires LiDAR sweep $\mathcal{P}_i(t_i)$ at $t_i = t_e - \Delta t_i$ ($\Delta t_e = 0$, delay $\Delta t_i \ge 0$) with noisy pose $\tilde{\boldsymbol{\xi}}_i = (x_i, y_i, z_i, \phi_i, \psi_i, \theta_i)$, and extracts BEV features $\mathbf{B}_i \in \mathbb{R}^{C\times H\times W}$. Intermediate-fusion methods warp $\{\mathbf{B}_i\}_{i\in\mathcal{A}_r}$ to the ego frame via maxout \cite{fcooper2019}, self-attention \cite{opv2v2022}, ConvGRUs \cite{v2vnet2020}, or heterogeneous transformers \cite{v2xvit2022}. Sparse grid methods \cite{where2comm2022,how2comm2023} send top-$K$ cells plus an $H\times W$ binary mask per sender, paying a bitmap floor of $N_r H W$ bits ($3.08$~KiB/frame for one RSU on a $100\times 252$ DAIR-V2X-C grid before transmitting a single feature value).

\paragraph{Running example.}
In Figure~\ref{fig:teaser}(a), Ego $e$ clearly observes truck $v_1$ ($42$ pillar hits across rear and side faces), whose occlusion shadow hides oncoming sedan $v_2$. Collaborators $r_1$ (delayed $100$~ms, shifted $1.8$~m) and $r_2$ both observe $v_1$, both observe hidden $v_2$, and each observes one orthogonal face of turning vehicle $v_3$. Grid-masked methods redundantly transmit delayed cells around $v_1$—corrupting Ego's $0$-ms boundary—and duplicate $v_2$. Intuitively, conditioned on Ego's view, \emph{remote reports of $v_1$ carry zero inferential value, one canonical report suffices for $v_2$, and the two partial views of $v_3$ synthesize one complete rigid body}.

\subsection{Confidence-Induced Deductive Source and Core Factorization}
\label{sec:bg-theory}

Let $\mathcal{E} = \mathcal{S}_e \cup \{s_e^{\mathrm{occ}}\}$ denote Ego's perceptual context, combining local object propositions $\mathcal{S}_e$ and a $180$-sector ($2^\circ$/sector, \texttt{uint16} cm range, $360$~B) polar occlusion fan $s_e^{\mathrm{occ}}$. Let $\mathcal{S} = \bigcup_{i\in\mathcal{A}_r}\mathcal{S}_i = \{s_1,\dots,s_N\}$ be candidate remote propositions aligned to $t_e$, each represented as
\begin{equation}
  s = \bigl\langle \mathcal{B},\; \mathcal{B}^{\mathrm{vis}},\; \mu,\; c,\; \boldsymbol{\Sigma} \bigr\rangle,
  \label{eq:prop-tuple}
\end{equation}
with oriented 3D box $\mathcal{B}=(x,y,z,l,w,h,\psi)$, visible envelope $\mathcal{B}^{\mathrm{vis}}\subseteq\mathcal{B}$, two-face completeness $\mu\in[0,1]$ ($\mu\ge 0.5$ indicates \texttt{FULL} length--width coverage), calibrated confidence $c\in(0,1]$ (writing $\mu(s), c(s), \mathcal{B}^{\mathrm{vis}}(s)$ for proposition $s$), and planar center covariance $\boldsymbol{\Sigma}\in\mathbb{S}_{++}^2$.

\begin{definition}[Confidence-Induced V2X Deductive Source]
\label{def:deductive-source}
Consider the rejection-sampling report mechanism that draws a candidate $\mathsf{U}\sim\mathrm{Uniform}(\mathcal{S})$ and accepts it with calibrated existence probability $c(\mathsf{U})$ (event $\mathsf{A}=1$). Conditioning on acceptance induces the parameter-free simplex source distribution \cite{xu2026rate} for every $s\in\mathcal{S}$:
\begin{equation}
  P_O(s) := \mathbb{P}(\mathsf{U}=s \mid \mathsf{A}=1) = \frac{c(s)}{\sum_{s'\in\mathcal{S}} c(s')}.
  \label{eq:source-po}
\end{equation}
\end{definition}

\paragraph{Bounded ego-conditioned geometric closure $T_{\mathcal{E}}^\delta$.}
We form an undirected spatial association graph on $\mathcal{E}\cup\mathcal{S}$ linking two propositions whenever $(\mathrm{IoU}_{\mathrm{BEV}}\ge \tau_{\mathrm{iou}} \text{ or } \|\mathbf{p}-\mathbf{p}'\|_2\le 2.1~\text{m})$ with compatible heading ($|\Delta\psi|_{\mathrm{sym}}\le 36^\circ$), and take its unique \emph{connected components} to partition $\mathcal{E}\cup\mathcal{S}$ into disjoint physical vehicle clusters $\{\mathcal{C}_k\}_{k=1}^{N_{\mathrm{cl}}}$ ($\mathcal{C}_k = \mathcal{E}_k \cup \mathcal{S}_k$). This instantiates a tag-seeded deductive system \cite{xu2026rate} with pairwise disjoint zero-distortion reconstruction sets. Within each $\mathcal{C}_k$, bounded deduction of depth $\delta\in\{0,1,2\}$ applies:
\textbf{(R0)~Polar free-space falsification:} isolated low-point remote candidates strictly inside Ego's clear line of sight ($r < r_{\mathrm{occ},e}(\theta) - \epsilon_{\mathrm{free}}$ with zero local ego hits) contradict LiDAR free space and are rejected.
\textbf{($\delta=1$)~Single-view dominance R1/R2:} if $s'\in\mathcal{C}_k$ geometrically covers $s$ ($\mu(s')\ge 0.5$ or $\mathcal{B}^{\mathrm{vis}}(s)\subseteq_\epsilon \mathcal{B}^{\mathrm{vis}}(s')$) and $c(s')\ge c(s)$, then $\{s'\}\vdash_1 s$ (Ego's $s_e(v_1)$ prunes remote $v_1$; the stronger remote view prunes duplicate $v_2$).
\textbf{($\delta=2$)~Complementary rigid-body synthesis R3:} strictly partial orthogonal views $s_1,s_2\in\mathcal{C}_k$ ($\mu(s_1)<0.5,\,\mu(s_2)<0.5$) spanning full vehicle extents synthesize a non-chaining full envelope $\hat{s}_{12}$ ($\mu(\hat{s}_{12})=1$) with confidence $c_{12}=1-(1-c(s_1))(1-c(s_2))$ and entail any fragment $s_3\in\mathcal{C}_k$ with $c(s_3)\le c_{12}$ ($\{s_1,s_2\}\vdash_2 s_3$).
Let $T_{\mathcal{E}}^\delta(\mathcal{T})$ denote all statements derivable from $\mathcal{E}\cup\mathcal{T}$ in $\delta$ steps ($T_{\mathcal{E}}^0(\mathcal{T})=\mathcal{E}\cup\mathcal{T}$). Initializing $\mathcal{A}\leftarrow\mathcal{S}$, scanning $s\in\mathcal{S}$ in ascending canonical order of $(\mathbf{1}[\mu(s)\ge 0.5],\, c(s),\, \mathrm{id}(s))$, and deleting $s$ ($\mathcal{A}\leftarrow\mathcal{A}\setminus\{s\}$) whenever full $\delta$-step closure invariance $T_{\mathcal{E}}^\delta(\mathcal{A}\setminus\{s\}) = T_{\mathcal{E}}^\delta(\mathcal{A})$ holds yields a closure-preserving \emph{irredundant core} $\mathcal{A}_{\mathcal{E},\delta}\subseteq\mathcal{S}$ and redundant complement $\mathcal{J}_{\mathcal{E},\delta}=\mathcal{S}\setminus\mathcal{A}_{\mathcal{E},\delta}$, satisfying $T_{\mathcal{E}}^\delta(\mathcal{A}_{\mathcal{E},\delta})=T_{\mathcal{E}}^\delta(\mathcal{S})$ and $\mathcal{A}_{\mathcal{E},2}\subseteq\mathcal{A}_{\mathcal{E},1}\subseteq\mathcal{A}_{\mathcal{E},0}=\mathcal{S}$ without requiring transitive closure beyond depth $\delta$; at $\delta=1$, acyclic dominance satisfies anti-exchange so $\mathcal{A}_{\mathcal{E},1}$ strictly equals the order-independent essential set $\mathrm{Ess}_1(\mathcal{S})$, while at $\delta=2$ it forms a minimal generating core coinciding with $\mathrm{Ess}_2(\mathcal{S})$ whenever no three-way symmetric R3 redundancy occurs (Proposition~\ref{prop:axioms}).

\begin{theorem}[Ego-Conditioned Core Rate--Distortion Factorization]
\label{thm:core-rd}
Specialized from \citet{xu2026rate}, under closure Jaccard distortion $d_{\mathrm{V2X}}^{(\delta)}(s,\hat{s}) = 1 - |T_{\mathcal{E}}^\delta(\mathcal{S})\cap T_{\mathcal{E}}^\delta((\mathcal{S}\setminus\{s\})\cup\{\hat{s}\})| \,/\, |T_{\mathcal{E}}^\delta(\mathcal{S})\cup T_{\mathcal{E}}^\delta((\mathcal{S}\setminus\{s\})\cup\{\hat{s}\})|$ over $\hat{s}\in T_{\mathcal{E}}^\delta(\mathcal{S})$, let $P_\delta := P_O(\mathcal{A}_{\mathcal{E},\delta})$ and $\pi_\delta(a):=c(a)/\sum_{a'\in\mathcal{A}_{\mathcal{E},\delta}}c(a')$. For all $\delta\in\{0,1,2\}$ and $D\ge 0$:
\begin{equation}
\begin{aligned}
  R_{\mathrm{V2X}}(D,\delta) &= P_\delta\, R^{(\mathcal{A}_{\mathcal{E},\delta})}\!\Bigl(\tfrac{D}{P_\delta}\Bigr), \\
  R_{\mathrm{V2X}}(0,\delta) &= P_\delta H(\pi_\delta) \le H(P_O),
\end{aligned}
\label{eq:rd-factorization}
\end{equation}
satisfying $R_{\mathrm{V2X}}(0,2)\le R_{\mathrm{V2X}}(0,1)\le R_{\mathrm{V2X}}(0,0)$.
\end{theorem}

\begin{remark}[Two-Mechanism Decomposition and $1$-Hop Design Choice]
\label{rem:two-mech}
Closure-fidelity coding \cite{xu2026rate} separates zero-distortion savings into \textbf{Mechanism~1} (eliminating redundant $\mathcal{J}_{\mathcal{E},\delta}$, saving $h_2(P_\delta)+(1-P_\delta)H(\pi_{\mathcal{J}})$) and \textbf{Mechanism~2} (sharing a surrogate across multiple essential statements to reduce $H(\pi_\delta)$ to hypergraph entropy $H_\Gamma(\pi_\delta)$). Because decentralized $1$-hop V2X collaborators hold separate views $s_1,s_2$ and Ego cannot know occluded $P_O$ a priori, V2X-NeSy enforces cluster-disjoint tag seeding ($H_\Gamma=H$), capturing Mechanism~1 ($99.97\%$ of real V2XSet savings; Section~\ref{sec:exp-ablation}) while preserving $0$-extra-RTT realizability and continuous $3$D box precision.
\end{remark}

\begin{corollary}[Closed-Form Deductive-Core Priority and Lagrangian $\lambda$-Duality]
\label{cor:priority}
Omitting $s\in\mathcal{S}$ incurs $d_\delta(s)=0$ if $s\in\mathcal{J}_{\mathcal{E},\delta}$ and $d_\delta(s)=|\Delta_\delta(s)|/|T_{\mathcal{E}}^\delta(\mathcal{S})|>0$ if $s\in\mathcal{A}_{\mathcal{E},\delta}$, where $\Delta_\delta(s):=T_{\mathcal{E}}^\delta(\mathcal{S})\setminus T_{\mathcal{E}}^\delta(\mathcal{S}\setminus\{s\})$. Ranking by marginal expected distortion reduction $P_O(s)d_\delta(s)$ yields the parameter-free priority (proved in Appendix~\ref{app:proofs}):
\begin{equation}
  \mathcal{U}_\delta(s;\mathcal{E}) = \mathbf{1}\!\left[s\in\mathcal{A}_{\mathcal{E},\delta}\right]\cdot c(s)\cdot |\Delta_\delta(s)|.
  \label{eq:priority-score}
\end{equation}
For fixed-length $68$-B ($544$-bit) tokens, selecting core items with $P_O(s)d_\delta(s) > \lambda\cdot 544$ is dual to top-$M$ ranking by $\mathcal{U}_\delta(s;\mathcal{E})$.
\emph{Operational roles:} $P_O,\pi_\delta$ act as simplex distributions only in the offline BA bound $R_{\mathrm{V2X}}(D,\delta)$ and regularizer $\tilde{R}(T_\kappa)$; online, constant $\sum_{s'}c(s')$ lets unnormalized $c(s)$ weight $\mathcal{U}_\delta$ and fusion directly, while $R_{\mathrm{V2X}},\lambda^*$ serve as offline audits.
\end{corollary}

\begin{figure*}[t]
  \centering
  \includegraphics[width=0.96\textwidth]{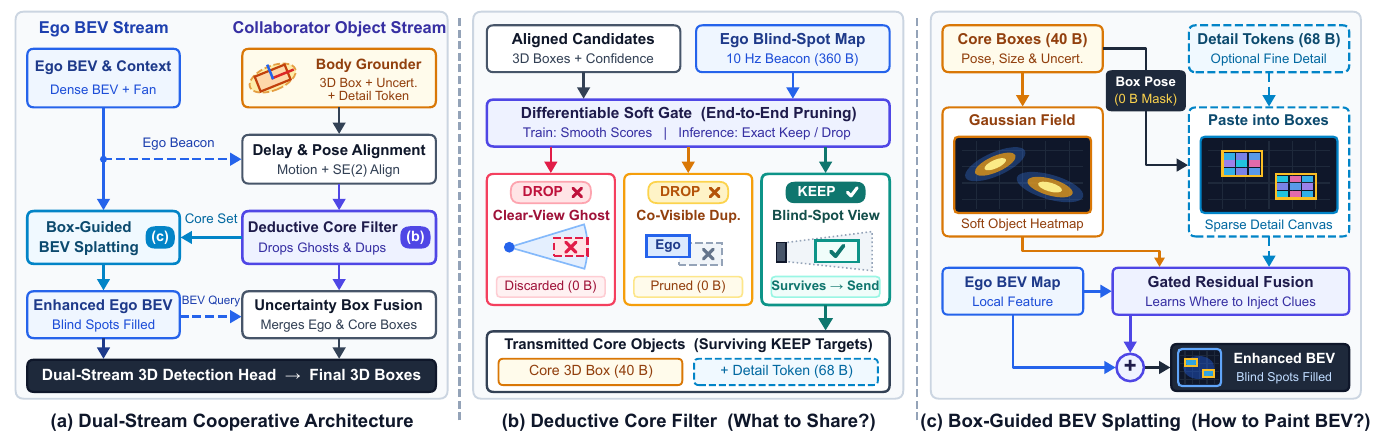}
  \caption{\textbf{Architecture of V2X-NeSy.} \textbf{(a)}~Dual-stream pipeline coupling Ego BEV enhancement with body-frame grounding, alignment, core filtering, and uncertainty box fusion. \textbf{(b)}~Deductive Core Filter dropping ghosts (\texttt{R0}) and duplicates (\texttt{R1/R2}) while keeping blind-spot/complementary views (\texttt{R3}). \textbf{(c)}~Box-Guided BEV Splatting painting Gaussian fields and tokens at core box poses ($0$-B mask).}
  \label{fig:architecture}
\end{figure*}

%% file: sections/method.tex
\section{Differentiable Neuro-Symbolic Architecture}
\label{sec:method}

Thresholding raw detector logits degrades under sparse occlusion and heterogeneous LiDAR densities, while box-only messages discard sub-decimeter boundary cues. Figure~\ref{fig:overview} summarizes our five-stage cooperative system, and Figure~\ref{fig:architecture} details the internal neuro-symbolic modules that preserve exact zero-temperature theorem recovery at inference.

\subsection{Body-Canonical Neural Proposition Grounding (NPG)}
\label{sec:method-npg}

In Figure~\ref{fig:teaser}(a), RSU $r_2$ views sedan $v_2$ from a $300$-beam vantage whereas CAV $r_1$ grazes only $v_2$'s front bumper; longitudinal range uncertainty far exceeds lateral uncertainty on the visible face. Intuitively, grounding each candidate inside its rigid-body frame $(u_{\mathrm{fwd}}, v_{\mathrm{left}})$ decouples geometry from viewing angle (Figure~\ref{fig:architecture}a). Therefore, NPG bilinearly samples a $4\times 4$ body-canonical BEV RoI $\mathbf{F}_m\in\mathbb{R}^{64\times 4\times 4}$ around proposal $\tilde{\mathcal{B}}_m$, concatenates a $10$-D physical observability vector $\mathbf{g}_m$ (log hit count, occupied pillar ratio, viewing azimuth $(\cos\alpha_m,\sin\alpha_m)$, dimensions, raw score), and predicts:
\begin{equation}
\begin{aligned}
  c_m &= \sigma(\ell_m^{\mathrm{exist}}), & \mu_m &= \sigma(\ell_m^{\mathrm{full}}), \\
  \mathcal{B}_m &= \tilde{\mathcal{B}}_m + \Delta\mathcal{B}_m, &
  \boldsymbol{\Sigma}_m^{\mathrm{body}} &= \mathrm{diag}\!\left(\sigma_{u,m}^2, \sigma_{v,m}^2\right).
\end{aligned}
\label{eq:npg}
\end{equation}
Rotating by heading $\psi_m$ and adding extrapolation noise $\sigma_{\mathrm{vel}}^2 \Delta t_i^2 \mathbf{I}_2$ forms ego-frame covariance $\boldsymbol{\Sigma}_m = \mathbf{R}(\psi_m)\boldsymbol{\Sigma}_m^{\mathrm{body}}\mathbf{R}(\psi_m)^\top + \sigma_{\mathrm{vel}}^2 \Delta t_i^2 \mathbf{I}_2 \in \mathbb{S}_{++}^2$. Each surviving core proposition packs into \textbf{$40$~bytes} ($26$~B geometry/confidence/completeness + $14$~B covariance and refinement residuals).

\subsection{Sender-Side Causal Kinematics, Geometric Neural-\texorpdfstring{$\mathrm{SE}(2)$}{SE(2)} Alignment, and Soft Deductive Closure}
\label{sec:method-closure}

To avoid asynchronous ghosting and alignment--pruning deadlocks, each collaborator $i$ aligns \emph{locally before deductive pruning} using Ego's $10$~Hz beacon. Senders estimate causal velocity $\mathbf{v}_m\!\in\!\mathbb{R}^2$ from two consecutive local frames via heading-projected finite differences and extrapolate $\mathbf{p}_m(t_e)=\mathbf{p}_m(t_i)+\mathbf{v}_m\Delta t_i$. Co-visible landmarks in Ego's beacon $\hat{\mathcal{E}}(t_e)$ then drive \textbf{purely geometric differentiable Neural-$\mathrm{SE}(2)$ registration} (zero Ego RoI features): for mutually nearest pairs $(a\!\in\!\hat{\mathcal{S}}_e,b\!\in\!\mathcal{S}_i)$ within $3.2$~m, an MLP predicts weights $w_{ab}$ from $5$ geometric/uncertainty scalars—Euclidean distance, Mahalanobis distance under $\boldsymbol{\Sigma}_a+\boldsymbol{\Sigma}_b$, confidences $(c_a,c_b)$, and $\mathrm{tr}(\boldsymbol{\Sigma}_a+\boldsymbol{\Sigma}_b)$. Two-pass uncertainty-weighted Kabsch SVD \cite{kabsch1976} on $\mathrm{SE}(2)$ computes $(\Delta x_i,\Delta y_i,\Delta\psi_i)$ gated by residual reduction $\gamma_i\!\in\![0,1]$ (clamped to $\pm 1.5$~m, $\pm 5.0^\circ$), aligning all propositions of agent $i$ \emph{prior to} pruning.

\paragraph{Temperature-annealed soft closure.}
Because hard indicator deletion $\mathbf{1}[s\in\mathcal{A}_{\mathcal{E},\delta}]$ is non-differentiable, we parameterize the pairwise dominance margin $g_\phi(s'\vdash s)$ over aligned cluster pairs (Figure~\ref{fig:architecture}b) with six constrained non-negative scalar parameters $\phi=(w_{\mathrm{iou}}, b_{\mathrm{iou}}, w_{\mathrm{mah}}, w_{\mathrm{qual}}, b_{\mathrm{ego}}, w_{\mathrm{comp}})$:
{\small
\begin{equation}
\begin{aligned}
  g_\phi(s'\!\vdash\!s) &= \min(g_{\mathrm{geom}},\, g_{\mathrm{qual}}),\;\;
  P_\phi = \sigma(g_\phi / T_\kappa), \\
  g_{\mathrm{geom}} &= w_{\mathrm{iou}}(\mathrm{IoU}\!-\!b_{\mathrm{iou}}) - w_{\mathrm{mah}}[d_{\mathrm{Mah}}\!-\!2.2]_+, \\
  g_{\mathrm{qual}} &= w_{\mathrm{qual}}\bigl(q(s')\!+\!b_{\mathrm{ego}}\mathbf{1}[s'\!\in\!\mathcal{E}]\!-\!q(s)\bigr) \\
  &\quad - w_{\mathrm{comp}}\Delta_{\mathrm{comp}}, \\
  q_{\mathrm{keep}}(s; T_\kappa) &= \textstyle\prod_{s'\succ s} \bigl(1 - P_\phi(s'\!\vdash_1\!s; T_\kappa)\bigr),
\end{aligned}
\label{eq:soft-closure}
\end{equation}}
where $q(s)=c(s)(0.55+0.45\mu(s))$ combines calibrated existence and completeness, and $\Delta_{\mathrm{comp}}(s',s)=(1-\mu(s'))\mu(s)|\sin(\alpha_{s'}-\alpha_s)|$ directly shields orthogonal complementary views (\texttt{R3}) against premature single-view pruning whenever $s'$ is partial (gated to $-\infty$ outside the spatial association neighborhood). Annealing $T_\kappa: 1.0\to 0.05$ propagates detection and rate gradients into NPG calibration and $\phi$; at inference, $T_\kappa \to 0^+$ yields exact binary entailment $\mathbf{1}[g_\phi(s'\vdash s)>0]$, \emph{recovering the monotone bounded-DAG deductive core $\mathcal{A}_{\mathcal{E},2}^{(\phi)}$ induced by the learned scalar thresholds $\phi$ with zero approximation gap to Theorem~\ref{thm:core-rd}}.

\paragraph{Zero-extra-RTT $1$-hop wireless execution.}
Ego piggybacks its $360$-B polar fan and $6$-B/obj landmarks (\texttt{int16} center, \texttt{uint8} confidence/variance, extrapolated to $t_e$) on standard $10$~Hz safety beacons ($\Delta t_b=100$~ms). Collaborators align via Neural-$\mathrm{SE}(2)$ and prune \texttt{R0+R1} before transmission. In \textbf{Mode~I (independent $1$-hop unicast, $0$ inter-sender coordination)}, Ego deduplicates cross-sender \texttt{R2+R3} at reception; in \textbf{Mode~II (CSMA overhearing)}, later senders also suppress overheard \texttt{R2+R3} on air.

\subsection{Zero-Bitmap Lagrangian Tokenization and Multi-Version BEV Splatting}
\label{sec:method-splat}

Because Ego receives aligned $40$-B core boxes $\mathcal{B}(v_2)$, each box \emph{implicitly defines its BEV support patch ($0$~B bitmap)}. On the sender, our \textbf{Lagrangian Canonical Tokenizer} subtracts box prior $\Phi_{\mathrm{box}}(\mathcal{B}_m)$ from body-canonical RoI $\mathbf{F}_m$, projects the residual to $4\times 16=64$ dims, and applies symmetric STE INT8 quantization ($64$ \texttt{int8} + $2$ \texttt{fp16} = \textbf{$68$~B/token}). Ranked deterministically by $\mathcal{U}_\delta(s;\mathcal{E})$ (Equation~\eqref{eq:priority-score}, default $\delta=2$; $c(s)$ as unnormalized weight, $|\Delta_\delta|$ strictly as a ranking factor), $\mathcal{U}_2$ governs tight proposition caps $K$, token budget $M$, and $0$-extra-fragment UEP core replication in $1{,}500$-B MTU free bytes (Section~\ref{sec:exp-robust}).

At the receiver (Figure~\ref{fig:architecture}c), our BEV Splatter renders: \textbf{(i)}~an \textbf{$8$-ch zero-extra-byte Symbolic Core Field} $\mathbf{S}_{\mathrm{sym}}\in\mathbb{R}^{8\times H\times W}$ from $40$-B cores via Mahalanobis kernels $\exp(-\frac{1}{2}\mathbf{r}^\top(\boldsymbol{\Sigma}_a + \epsilon\mathbf{I}_2)^{-1}\mathbf{r})$ and $(c_a, \cos\psi_a, \sin\psi_a, l_a, w_a, z_a, \mu_a)$, using individual $c_a$ as a density-invariant weight (no frame normalization $P_O/\pi_\delta$, no $|\Delta_\delta|$ scaling); and \textbf{(ii)}~a \textbf{$64$-ch Residual Canvas} $\mathbf{S}_{\mathrm{tok}}\in\mathbb{R}^{64\times H\times W}$ inverse-splatted via batched $(M,64,H,W)$ bilinear \texttt{grid\_sample} onto Ego's $0$-ms grid ($+0.24$~ms over V2). From $\mathbf{Z}_e = [\mathbf{B}_e,\, \mathbf{S}_{\mathrm{sym}},\, \mathbf{S}_{\mathrm{tok}}]\in\mathbb{R}^{328\times H\times W}$, a gated neck computes
\begin{equation}
  \tilde{\mathbf{B}}_e = \mathrm{SiLU}\!\Bigl(\mathbf{B}_e + \sigma\bigl(f_{\mathrm{gate}}(\mathbf{Z}_e)\bigr) \odot f_{\mathrm{delta}}(\mathbf{Z}_e)\Bigr),
  \label{eq:gated-splat}
\end{equation}
paired in dual-stream synthesis (Algorithm~\ref{alg:v2xnesy}, Appendix~\ref{app:algo}) with cluster-wise $2\times 2$ Bayesian precision fusion ($\boldsymbol{\Lambda}_{\mathrm{fuse}}=\sum_{m\in\mathcal{C}_k}\boldsymbol{\Sigma}_m^{-1}$; weighted by individual $c_m$ as frame normalization cancels within $\mathcal{C}_k$) and Set Cross-Attention. At inference, IoU-matched set and canvas boxes are linearly blended with circular heading averaging ($\alpha_{\mathrm{ego}}, \alpha_{\mathrm{blind}}, \tau_{\mathrm{nov}}$ calibrated on \texttt{validate}; Section~\ref{sec:exp-ablation}) before rotated NMS.

\paragraph{Multi-version deployment spectrum and objective.}
One architecture spans three tiers:
\textbf{V1 (PnP-Lite, $0.48$M params, $0.62$--$0.75$~KiB)} freezes off-the-shelf backbones (\texttt{PointPillars}/\texttt{SECOND}) for zero-joint-training cross-backbone cooperation;
\textbf{V2 (E2E-Prop, $10.30$M, $M=0$, $0.61$--$0.72$~KiB; $K=8$ at $0.63$~KiB)} co-trains backbone and $8$-ch splatter with $0$~B tokens; and
\textbf{V3 (E2E-Tok, $10.30$M, $M=32$ at $2.22$--$2.80$~KiB; $M=64$ at $4.36$~KiB)} adds $68$-B INT8 tokens from the same checkpoint. E2E training minimizes $\mathcal{L}_{\mathrm{total}} = \mathcal{L}_{\mathrm{coop\text{-}det}} + 0.35\,\mathcal{L}_{\mathrm{local\text{-}det}} + \lambda_{\mathrm{ns}}(\mathcal{L}_{\mathrm{NPG\text{-}BCE}} + \mathcal{L}_{\mathrm{NLL}}(\boldsymbol{\Sigma}) + \mathcal{L}_{\mathrm{SE2}} + 0.4\,\mathcal{L}_{\mathrm{closure}} + \beta_{\mathrm{rate}}\,\tilde{R}(T_\kappa))$ using focal \cite{focalloss2017} and smooth-$\ell_1$ losses, where $\tilde{R}(T_\kappa)=\tilde{P}\,H(\tilde{\pi})$ ($\tilde{p}_s=P_O(s)q_{\mathrm{keep}}(s;T_\kappa)$, using $P_O$ as a simplex distribution) differentiates $R_{\mathrm{V2X}}(0,\delta)$ (main model sets $\beta_{\mathrm{rate}}\!=\!0$ for $\mathrm{ECE}_q$ calibration; $\beta_{\mathrm{rate}}\!>\!0$ ablated in Section~\ref{sec:exp-ablation}, Table~\ref{tab:app-theory-closure}).

%% file: sections/experiments.tex
\section{Experiments}
\label{sec:experiments}

\begin{table*}[t]
  \caption{Full $3$-seed ($\{2027,2028,2029\}$, $\text{mean}\pm\text{SD}$) blind-test 3D detection across nine E2E families on V2XSet \texttt{test} ($2{,}796$ causal seqs, $19$ unseen scenarios; val-calibrated V2X-NeSy; payload $\text{SD}\le 0.05$~KiB; full sweeps in Table~\ref{tab:app-protocol-seeds}). $^{\ast}$Zero-training deterministic rule-only baseline on a fixed frozen detector (no training-seed variance). $^{\dagger}$Every seed beats every seed of all nine families (sign-flip vs.\ CoAlign-32x $p=3.05\times 10^{-5}$).}
  \label{tab:main-v2xset}
  \vspace{-4pt}
  \begin{center}
  \renewcommand{\arraystretch}{0.83}
  \resizebox{\textwidth}{!}{%
  \begin{tabular}{llccccccc}
    \toprule
    & & & \multicolumn{3}{c}{Perfect ($0$~ms, $0.0$~m)} & \multicolumn{3}{c}{Noisy ($100$~ms, $0.2$~m / $0.2^\circ$)} \\
    \cmidrule(lr){4-6}\cmidrule(lr){7-9}
    Method & Paradigm & Params & KiB$\downarrow$ & AP@0.5$\uparrow$ & AP@0.7$\uparrow$ & KiB$\downarrow$ & AP@0.5$\uparrow$ & AP@0.7$\uparrow$ \\
    \midrule
    No Fusion (Single-Agent) & Full E2E & $8.06$M & $0.00$ & $66.52\!\pm\!1.06$ & $49.32\!\pm\!0.85$ & $0.00$ & $66.52\!\pm\!1.06$ & $49.32\!\pm\!0.85$ \\
    Early Fusion (Raw LiDAR) & Full E2E & $8.06$M & $951.4$ & $74.13\!\pm\!0.92$ & $55.01\!\pm\!1.95$ & $952.0$ & $66.52\!\pm\!1.26$ & $30.87\!\pm\!0.64$ \\
    Late Fusion (3D Boxes) & Full E2E & $8.06$M & $1.10$ & $68.54\!\pm\!1.05$ & $48.73\!\pm\!0.77$ & $1.10$ & $59.54\!\pm\!1.01$ & $30.48\!\pm\!0.72$ \\
    Det.\ Core-Prop ($\delta\!=\!2$)$^{\ast}$ & Rule-Only & $8.06$M & $0.92$ & $74.08$ & $54.64$ & $0.93$ & $71.50$ & $46.67$ \\
    \midrule
    F-Cooper-32x \cite{fcooper2019} & Full E2E & $8.69$M & $225.0$ & $78.59\!\pm\!0.47$ & $60.34\!\pm\!0.40$ & $225.1$ & $76.78\!\pm\!0.46$ & $56.76\!\pm\!0.55$ \\
    AttFuse \cite{opv2v2022} (FP32) & Full E2E & $8.06$M & $14{,}397$ & $82.03\!\pm\!0.09$ & $69.74\!\pm\!0.24$ & $14{,}406$ & $78.37\!\pm\!0.09$ & $53.98\!\pm\!0.15$ \\
    V2VNet \cite{v2vnet2020} (FP32) & Full E2E & $15.20$M & $14{,}397$ & $74.61\!\pm\!0.49$ & $57.36\!\pm\!0.87$ & $14{,}406$ & $73.71\!\pm\!0.47$ & $54.48\!\pm\!0.95$ \\
    V2X-ViT \cite{v2xvit2022} (FP32) & Full E2E & $13.54$M & $14{,}397$ & $83.64\!\pm\!0.17$ & $69.73\!\pm\!0.23$ & $14{,}406$ & $80.93\!\pm\!0.20$ & $61.03\!\pm\!0.58$ \\
    Where2comm \cite{where2comm2022} ($K\!=\!64$) & Full E2E & $8.88$M & $9.32$ & $77.28\!\pm\!0.77$ & $60.20\!\pm\!0.47$ & $9.32$ & $75.37\!\pm\!0.67$ & $55.88\!\pm\!0.59$ \\
    How2comm \cite{how2comm2023} ($K\!=\!64$) & Full E2E & $9.72$M & $9.32$ & $74.47\!\pm\!1.35$ & $58.38\!\pm\!2.25$ & $9.32$ & $73.29\!\pm\!1.36$ & $54.08\!\pm\!2.03$ \\
    CoAlign-32x \cite{coalign2023} & Full E2E & $11.64$M & $226.2$ & $83.01\!\pm\!1.18$ & $69.13\!\pm\!0.74$ & $226.4$ & $82.09\!\pm\!0.94$ & $64.40\!\pm\!0.55$ \\
    CoAlign-8x \cite{coalign2023} & Full E2E & $11.64$M & $901.1$ & $84.15\!\pm\!0.25$ & $70.96\!\pm\!0.46$ & $901.7$ & $83.20\!\pm\!0.23$ & $65.93\!\pm\!0.42$ \\
    CodeFilling \cite{codefilling2024} ($K\!=\!64$) & Full E2E & $10.08$M & $1.86$ & $74.97\!\pm\!0.96$ & $55.28\!\pm\!1.00$ & $1.86$ & $73.15\!\pm\!0.69$ & $53.49\!\pm\!0.74$ \\
    CoSDH \cite{cosdh2025} ($K\!=\!64$) & Full E2E & $9.25$M & $5.33$ & $78.00\!\pm\!0.17$ & $59.87\!\pm\!0.47$ & $5.34$ & $75.53\!\pm\!0.36$ & $55.47\!\pm\!0.46$ \\
    \midrule
    \rowcolor{oursrow}\textbf{V2X-NeSy V1} (PnP Prop) & Frozen+$0.48$M & \textbf{0.48M} & $0.75$ & $79.92\!\pm\!0.30$ & $61.99\!\pm\!1.00$ & $0.75$ & $78.48\!\pm\!0.33$ & $56.28\!\pm\!0.84$ \\
    \rowcolor{oursrow}\textbf{V2X-NeSy V2-UltraLow} ($K\!=\!8$) & Full E2E & $10.30$M & \textbf{0.63} & $81.40\!\pm\!0.60$ & $68.15\!\pm\!0.75$ & \textbf{0.63} & $80.99\!\pm\!0.54$ & $66.19\!\pm\!0.86$ \\
    \rowcolor{oursbest}\textbf{V2X-NeSy V2} ($M\!=\!0$) & Full E2E & $10.30$M & $0.72$ & $84.20\!\pm\!0.98$ & $70.57\!\pm\!1.22$ & $0.72$ & $83.44\!\pm\!1.03$ & $67.73\!\pm\!1.27$ \\
    \rowcolor{oursbest}\textbf{V2X-NeSy V3} ($M\!=\!32$) & Full E2E & $10.30$M & $2.79$ & $84.17\!\pm\!0.99$ & $71.28\!\pm\!1.28$ & $2.80$ & $83.45\!\pm\!1.00$ & $68.51\!\pm\!1.37^{\dagger}$ \\
    \rowcolor{oursbest}\textbf{V2X-NeSy V3-Max} ($M\!=\!64$) & Full E2E & $10.30$M & $4.35$ & $\mathbf{84.21\!\pm\!0.96}$ & $\mathbf{71.48\!\pm\!1.22}$ & $4.36$ & $\mathbf{83.47\!\pm\!1.01}$ & $\mathbf{68.62\!\pm\!1.29}^{\dagger}$ \\
    \bottomrule
  \end{tabular}%
  }
  \end{center}
\end{table*}

We follow a validation-first, blind-test-second protocol covering setup (Section~\ref{sec:exp-setup}), \texttt{validate} calibration (Section~\ref{sec:exp-val}), blind benchmarks (Section~\ref{sec:exp-main}), stress/erasure tests (Section~\ref{sec:exp-robust}), and ablations, theorem audits, and latency (Section~\ref{sec:exp-ablation}).

\subsection{Experimental Setup}
\label{sec:exp-setup}

\paragraph{Benchmarks, baselines, and full-bit accounting.}
We evaluate on \textbf{V2XSet} \cite{v2xvit2022} ($6{,}628$ train, $597$ validate, $2{,}834$ blind-test frames [$2{,}796$ causal sequences] across $19$ unseen scenarios under \emph{Perfect} [$0$~ms, $0$~m] and \emph{Noisy} [$100$~ms, $\sigma_{xy}=0.2$~m, $\sigma_\psi=0.2^\circ$]) and real-world \textbf{DAIR-V2X-C} \cite{dairv2x2022} ($40$-beam CAV + $300$-beam RSU; disjoint $4{,}479$ \texttt{train\_sub90} / $334$ \texttt{dev10} split, reserving all $1{,}783$ official \texttt{val.json} frames for blind testing). Sharing identical PointPillars encoders \cite{pointpillars2019} (Appendix~\ref{app:algo}), we benchmark \textbf{No/Early/Late Fusion}, rule-only \textbf{Det.\ Core-Prop}, and \textbf{nine E2E intermediate-fusion families}: \textbf{F-Cooper} \cite{fcooper2019}, \textbf{AttFuse} \cite{opv2v2022}, \textbf{V2VNet} \cite{v2vnet2020}, \textbf{V2X-ViT} \cite{v2xvit2022}, \textbf{Where2comm} \cite{where2comm2022}, \textbf{How2comm} \cite{how2comm2023}, \textbf{CoAlign} \cite{coalign2023}, \textbf{CodeFilling} \cite{codefilling2024}, and \textbf{CoSDH} \cite{cosdh2025}. Payloads count $100\%$ of application bits ($24$-B headers, spatial bitmaps [$1{,}056$~B on V2XSet; $3{,}150$~B on DAIR], hybrid boxes, and V2X-NeSy's $360$-B fan, $6$-B landmarks, $40$-B cores, and $68$-B INT8 tokens). Significance uses $B=2{,}000$ cluster bootstrap $95\%$ CIs, exact $2^{19}$ sign-flip tests, and $3$ training seeds ($\{2027,2028,2029\}$).

\subsection{Validation-Set Auxiliary Design Analysis}
\label{sec:exp-val}

On V2XSet \texttt{validate} ($597$ Noisy frames; Appendix Figure~\ref{fig:qual-diag}e), disabling core pruning ($\delta=0$) uses $0.86$~KiB for $77.20\%$ AP@0.7 ($77.77\%$ at $2.65$~KiB, $M=32$). Enabling $\delta=2$ \emph{cuts proposition payload by $28.1\%$ to $0.62$~KiB while raising validation AP@0.7 to $78.23\%$ ($79.41\%$ at $2.54$~KiB, $M=32$)}, plateauing at $M=32$ ($M=64$ adds $+0.12$). Calibrating a single unified inference blend strictly on \texttt{validate} ($\alpha_{\mathrm{ego}}=0.25, \alpha_{\mathrm{blind}}=0.15, \tau_{\mathrm{nov}}=0.50$) lifts validation AP@0.7 to $79.34\%$ (\textbf{V2}) and $80.58\%$ (\textbf{V3}). We freeze all choices before blind testing.

\begin{figure*}[t]
  \centering
  \includegraphics[width=0.96\textwidth]{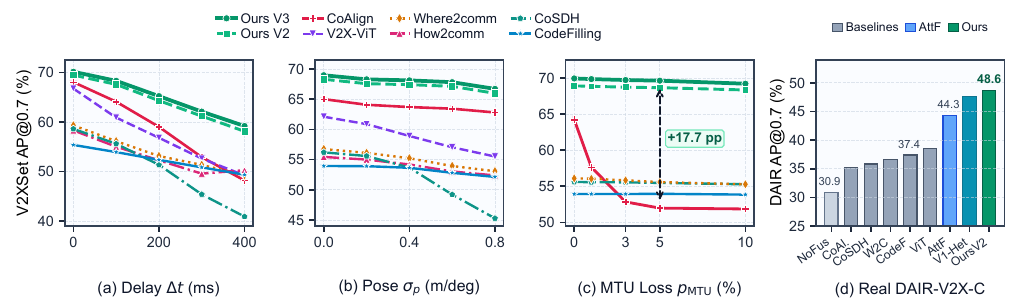}
  \vspace{-2pt}
  \caption{\textbf{Spatiotemporal, wireless MTU packet-erasure, and real-world DAIR-V2X-C frontiers.}
  \textbf{(a)}~Delay ($0\to 400$~ms, $\sigma_p=0.2$).
  \textbf{(b)}~Pose drift ($0\to 0.8$~m/deg, $\Delta t=100$~ms).
  \textbf{(c)}~$1{,}500$-B MTU erasure ($0\to 10\%$; full audit in Figure~\ref{fig:packet-loss}).
  \textbf{(d)}~DAIR-V2X-C blind \texttt{val.json} ($1{,}783$ frames, Union AP@0.7).}
  \label{fig:degrad-dair}
\end{figure*}

\subsection{Main Blind-Test Results Across Benchmarks}
\label{sec:exp-main}

\paragraph{V2XSet official blind test.}
Table~\ref{tab:main-v2xset} ($3$-seed $\text{mean}\pm\text{SD}$ across all trained models) and Figure~\ref{fig:teaser}(b) yield three findings.
\textbf{First, V2X-NeSy outperforms all nine baseline families under asynchronous noisy channels—including ultra-low-rate codebook and supply--demand methods.} At $2.80$~KiB ($0$~B bitmap), \textbf{V3} ($M=32$) reaches $83.45\pm 1.00\% / \mathbf{68.51\pm 1.37\%}$ AP@0.5/0.7, with every seed ($67.22\%, 68.36\%, 69.94\%$) beating every seed of peak CoAlign-8x ($65.93\pm 0.42\%$ at $901.7$~KiB, \textbf{$+2.58$~pp} at $323\times$ lower rate) and CoAlign-32x ($64.40\pm 0.55\%$ at $226.4$~KiB, \textbf{$+4.11$~pp} at $81\times$; \texttt{seed=2027}: $17\text{W-}2\text{L}$, $p=3.05\times 10^{-5}$, Table~\ref{tab:app-sig}). Against ultra-low-rate baselines, CodeFilling ($K=64$, $1.86$~KiB, $53.49\pm 0.74\%$) hits the $1.83$~KiB bitmap floor while $1$-B VQ blurs yaw, and CoSDH ($K=64$, $5.34$~KiB, $55.47\pm 0.46\%$) pays dual bitmaps while unaligned boxes degrade under drift: \textbf{V3} beats CodeFilling by \textbf{$+15.02$~pp} and CoSDH by \textbf{$+13.04$~pp} at $1.91\times$ lower rate; zero-token \textbf{V2} ($0.72$~KiB, $67.73\pm 1.27\%$) beats CoAlign-8x by $+1.80$~pp at $1{,}249\times$ lower rate and CodeFilling by $+14.24$~pp at \textbf{$2.57\times$ lower rate}; \textbf{V2-UltraLow} ($0.63$~KiB, $66.19\pm 0.86\%$) edges CoAlign-8x at $1{,}431\times$ lower rate ($+1.79$~pp over CoAlign-32x, $19\text{W-}0\text{L}$, $p=3.81\times 10^{-6}$).
\textbf{Second, $1$-hop $10$~Hz beacon execution preserves $>98.8\%$ of oracle precision with zero extra wireless RTT.} Under leak-free sender pruning against $100$-ms stale beacons fused with live $0$-ms Ego features (Table~\ref{tab:app-protocol-seeds}), \textbf{V2/V3} achieve \textbf{$68.13\%$ / $69.07\%$} ($-0.76$ / $-0.78$~pp staleness cost), requiring only \textbf{$0.81$~KiB} (\textbf{V2}) and \textbf{$2.11$~KiB} (\textbf{V3}) on air under independent Mode-I unicast.
\textbf{Third, end-to-end co-adaptation matches or surpasses uncompressed dense fusion on ideal channels}, reaching $3$-seed Perfect AP@0.7 of $70.57\pm 1.22\%$ (\textbf{V2}), $71.28\pm 1.28\%$ (\textbf{V3}, every seed [$70.09\%, 71.12\%, 72.63\%$] exceeding $14.1$~MiB FP32 AttFuse [$69.74\pm 0.24\%$] and V2X-ViT [$69.73\pm 0.23\%$] while matching $14.1$~MiB CoAlign [$71.36\pm 0.42\%$]), and $\mathbf{71.48\pm 1.22\%}$ (\textbf{V3-Max}, $3{,}310\times$ lower rate than CoAlign FP32).

\begin{table}[t]
  \caption{Real-world blind evaluation on DAIR-V2X-C \texttt{val.json} ($1{,}783$ frames, $40$-beam CAV + $300$-beam RSU) under Union GT and $0.2$~m/$0.2^\circ$ extrinsic drift.}
  \label{tab:main-dair}
  \begin{center}
  \renewcommand{\arraystretch}{0.91}
  \resizebox{\columnwidth}{!}{%
  \begin{tabular}{lcccc}
    \toprule
    Method & KiB$\downarrow$ & Drift $0.2$ AP70 & AP@0.5$\uparrow$ & AP@0.7$\uparrow$ \\
    \midrule
    No Fusion ($40$-beam) & $0.00$ & $30.85$ & $40.50$ & $30.85$ \\
    CoAlign-32x (E2E) & $357.63$ & $31.78$ & $50.82$ & $35.21$ \\
    CoSDH \cite{cosdh2025} ($K\!=\!64$) & $7.54$ & $32.05$ & $51.43$ & $35.84$ \\
    Where2comm ($K\!=\!64$) & $10.07$ & $32.16$ & $52.22$ & $36.59$ \\
    V2VNet-32x (E2E) & $357.33$ & $31.64$ & $52.44$ & $36.80$ \\
    CodeFilling \cite{codefilling2024} ($K\!=\!64$) & $2.87$ & $32.33$ & $53.28$ & $37.41$ \\
    V2X-ViT-32x (E2E) & $357.33$ & $34.45$ & $52.75$ & $38.48$ \\
    F-Cooper-32x (E2E) & $357.33$ & $33.67$ & $55.98$ & $40.33$ \\
    AttFuse-32x (E2E) & $357.33$ & $36.75$ & $58.27$ & $44.32$ \\
    \midrule
    \rowcolor{oursrow}\textbf{Ours V1} ($\text{PP}\!\leftarrow\!\text{PP}$ PnP) & $0.62$ & $34.75$ & $68.14$ & $41.84$ \\
    \rowcolor{oursrow}\textbf{Ours V1} ($\text{SEC}\!\leftarrow\!\text{PP}$ Het.) & $0.62$ & $35.41$ & $\mathbf{70.82}$ & $47.57$ \\
    \rowcolor{oursbest}\textbf{Ours V2} (E2E-Prop) & \textbf{0.61} & $\mathbf{39.16}$ & $63.30$ & $\mathbf{48.63}$ \\
    \rowcolor{oursbest}\textbf{Ours V3} (E2E-Tok32) & $2.22$ & $38.98$ & $63.27$ & $48.25$ \\
    \bottomrule
  \end{tabular}%
  }
  \end{center}
\end{table}

\paragraph{Real-world heterogeneous DAIR-V2X-C.}
In Table~\ref{tab:main-dair} and Figure~\ref{fig:degrad-dair}(d), on DAIR-V2X-C's $100\times 252$ grid, CodeFilling ($2.87$~KiB, $37.41\%$) and CoSDH ($7.54$~KiB, $35.84\%$) lag \textbf{V2X-NeSy V2} ($0.61$~KiB) by \textbf{$+11.22$--$+12.79$~pp AP@0.7} at $4.7\times$--$12.4\times$ lower rate; V2 beats AttFuse-32x ($44.32\%$, $357.3$~KiB) by $+4.31$~pp and leads under $0.2$~m/$0.2^\circ$ drift ($39.16\%$ vs.\ AttFuse's $36.75\%$). Without cross-beam adaptation, the $7.5\times$ density shift ($300\!\to\!40$-beam) lets domain-invariant \textbf{V2} ($48.63\%$) edge unadapted \textbf{V3} ($48.25\%$), whereas cross-beam token adaptation in frozen \textbf{V1} ($\text{SEC}_{40}\!\leftarrow\!\text{PP}_{300}$) lifts AP@0.7 by $+1.13$~pp ($46.44\!\to\!47.57\%$) while cutting ECE by $88.3\%$--$93.2\%$ (Table~\ref{tab:app-hetero}).

\subsection{Spatiotemporal, Packet-Erasure, and Scene-Strata Robustness}
\label{sec:exp-robust}

In Figure~\ref{fig:degrad-dair}(a--b), specialist baselines excel on only one axis: at $400$~ms lag, flow-based How2comm ($50.26\%$) overtakes CodeFilling ($49.35\%$), V2X-ViT ($49.20\%$), CoAlign ($48.19\%$), and CoSDH ($40.90\%$); at $0.8$~m/$0.8^\circ$ drift, pose-graph CoAlign retains $62.80\%$. Unifying causal kinematics, canonical tokens, and Neural-$\mathrm{SE}(2)$, \textbf{V2X-NeSy V3} leads \emph{both} axes—\textbf{$59.17\%$ at $400$~ms} ($+8.91$ over How2comm) and \textbf{$66.71\%$ at $0.8$~m/$0.8^\circ$} ($+3.91$ over CoAlign)—and scales across distance strata (Figure~\ref{fig:qual-diag}f: near $\mathbf{90.95\%}$, mid $\mathbf{75.49\%}$, far $50$--$140$~m $\mathbf{38.72\%}$, $+7.02$ over CoAlign) and collaborator counts ($64.06\%\to 72.40\%\to 70.77\%$).

\paragraph{Wireless packet erasure and beacon drop resilience.}
Figure~\ref{fig:degrad-dair}(c) and Appendix Figure~\ref{fig:packet-loss} / Table~\ref{tab:app-packet-loss} evaluate three lossy-channel tracks across all $2{,}796$ noisy blind-test sequences:
\textbf{(i)~Fair link erasure ($p_{\mathrm{link}}\!\in\![10\%,50\%]$):} under identical collaborator-drop masks, \textbf{V3} retains \textbf{$67.44\%$ at $30\%$} ($+6.02$ over CoAlign, $p=2.29\times 10^{-5}$) and \textbf{$65.56\%$ at $50\%$} ($+6.40$ over CoAlign's $59.16\%$, $19\text{W-}0\text{L}$, $p=3.81\times 10^{-6}$—still exceeding zero-loss CoAlign).
\textbf{(ii)~$1{,}500$-B IEEE~802.11p MTU erasure \& $\mathcal{U}_2$-UEP ($p_{\mathrm{MTU}}\!\in\![1\%,20\%]$):} splitting each payload into $1{,}472$-B UDP datagrams exposes the fragmentation cliff of dense features—CoAlign (${\sim}52$ frags) collapses $-12.4$~pp to $51.98\%/51.86\%$ at $5\%/10\%$, whereas single-datagram \textbf{V2} ($68.66\% / 68.34\%$) and split \textbf{V3} (\textbf{$69.63\% / 69.21\%$}) lead by \textbf{$+17.65$/$+17.35$~pp} ($19\text{W-}0\text{L}$, $p=3.81\!\times\!10^{-6}$). Furthermore, piggybacking up to $3$ top-$\mathcal{U}_2$ $40$-B core replicas into free bytes of V3's 2nd datagram ($0$ extra UDP frags, full-bit accounting; Figure~\ref{fig:packet-loss}c) lifts AP@0.7 at $10\%/20\%$ loss from $69.02\%/68.03\%$ to \textbf{$69.27\%/68.53\%$} ($13\text{W-}0\text{L}$, $p=2.44\!\times\!10^{-4}$), beating byte-matched random UEP by \textbf{$+0.14$/$+0.30$~pp} ($9\text{W-}1\text{L}/11\text{W-}0\text{L}$, $p\!\le\!3.9\!\times\!10^{-3}$).
\textbf{(iii)~Ego $10$~Hz beacon drops ($p_{\mathrm{beacon}}\!\in\![10\%,30\%]$):} falling back to the $200$-ms extrapolated beacon on a single miss and unpruned $\delta=0$ on two consecutive misses keeps \textbf{V2/V3} rock-steady at \textbf{$68.18\%$ / $68.93\%$} even at $30\%$ beacon loss (at only $+0.05$~KiB mean overhead).

\begin{table*}[t]
  \begin{minipage}[t]{0.488\textwidth}
    \caption{Causal component, soft-closure, and dual-stream ablations on V2XSet blind test (\emph{Noisy}, $2{,}796$ seqs, \texttt{seed=2027}; exact $2^{19}$ $p$-values).}
    \label{tab:ablation}
    \begin{center}
    \resizebox{\linewidth}{!}{%
    \begin{tabular}{lcccc}
      \toprule
      Variant & KiB$\downarrow$ & AP50 & AP70$\uparrow$ & Exact $p$ / Note \\
      \midrule
      Det.\ Core-Prop / V1 PnP-Prop & $0.93$/$0.76$ & $71.50$/$78.74$ & $46.67$/$56.46$ & $3.81\!\times\!10^{-6}$ \\
      Canvas-Only w/o $8$-ch $\mathbf{S}_{\mathrm{sym}}$ & $0.00$ & $72.10$ & $54.57$ & Base BEV head \\
      Canvas-Only $+8$-ch $\mathbf{S}_{\mathrm{sym}}$ (V2) & $0.72$ & $80.63$ & $59.39$ & $4.96\!\times\!10^{-5}$ ($+4.81$) \\
      Canvas-Only $+\mathbf{S}_{\mathrm{sym}}\!+\!\mathbf{S}_{\mathrm{tok}}$ (V3) & $2.79$ & $81.03$ & $62.01$ & $3.81\!\times\!10^{-6}$ ($+2.62$) \\
      Dual-Stream w/o $8$-ch $\mathbf{S}_{\mathrm{sym}}$ & $0.72$ & $83.02$ & $66.54$ & $-1.05$ vs.\ Full V2 \\
      \midrule
      E2E w/o Causal Velocity & $0.71$ & $82.55$ & $62.88$ & $1.91\!\times\!10^{-5}$ ($-4.69$) \\
      E2E w/o Neural-$\mathrm{SE}(2)$ ($0.2$/$0.8$m) & $0.72$/$0.94$ & $82.68$/$67.25$ & $64.62$/$47.13$ & $-2.95$ / $-18.84$ (vs.\ $65.97$) \\
      E2E w/o Rule R0 Free-Space & $0.72$ & $83.16$ & $67.51$ & $3.30\!\times\!10^{-3}$ ($13$W-$1$L) \\
      w/o Soft Annealing (Hard V3) & $3.03$ & $81.50$ & $68.01$ & $+43\%$ Prop, $p_{50}\!=\!3.4\!\times\!10^{-3}$ \\
      E2E Unpruned ($\delta\!=\!0, M\!=\!0 / 32$) & $1.23$/$3.17$ & $82.98$/$82.99$ & $68.40$/$68.50$ & $+72\%$ Prop, $p_{70}\!=\!0.171$ \\
      \midrule
      \rowcolor{oursrow}\textbf{Set-Only} (V2/V3, $M\!=\!0/32$) & $0.72$/$2.79$ & $84.03$/$84.02$ & $68.64$/$69.65$ & $32.8$/$35.5$~ms ($28$--$30$~Hz) \\
      \rowcolor{oursrow}\textbf{Full V2/V3} (Default) & \textbf{0.72}/$2.78$ & $83.23$/$83.26$ & $67.57$/$68.29$ & Uncal.\ default \\
      \rowcolor{oursbest}\textbf{Full V2/V3} (Val-Cal.) & \textbf{0.72}/$2.79$ & $\mathbf{84.30}$/$\mathbf{84.31}$ & $69.02$/$\mathbf{69.95}$ & $p\!\le\!0.049$ vs.\ Set-Only \\
      \bottomrule
    \end{tabular}%
    }
    \end{center}
  \end{minipage}\hfill
  \begin{minipage}[t]{0.484\textwidth}
    \caption{Matched compute latency on one NVIDIA A800 GPU ($5$ runs, mean $\pm$ SD), analytical $27$~Mbps DSRC serialization \cite{arena2019dsrc}, and $3$-seed Noisy AP70.}
    \label{tab:latency}
    \begin{center}
    \resizebox{\linewidth}{!}{%
    \begin{tabular}{lcccc}
      \toprule
      Method & Params & Compute (ms) & Serial.\ $27$M & AP70$\uparrow$ \\
      \midrule
      No Fusion & $8.06$M & $6.74\pm 0.39$ & $0.00$~ms & $49.32$ \\
      F-Cooper / AttFuse-32x & $8.69$M & $10.13$ / $10.81$ & $68.31$~ms & $56.76$/$57.00$ \\
      Where2comm ($K\!=\!64$) & $8.88$M & $10.78\pm 0.02$ & $2.83$~ms & $55.88$ \\
      CodeFilling ($K\!=\!64$) & $10.08$M & $11.67\pm 0.10$ & $0.56$~ms & $53.49$ \\
      How2comm ($K\!=\!64$) & $9.72$M & $16.83\pm 0.19$ & $2.83$~ms & $54.08$ \\
      CoSDH ($K\!=\!64$) & $9.25$M & $19.23\pm 0.37$ & $1.62$~ms & $55.47$ \\
      CoAlign-32x & $11.64$M & $25.45\pm 0.53$ & $68.66$~ms & $64.40$ \\
      V2VNet-32x / V2X-ViT & $15.8$/$14.2$M & $38.46$ / $87.29$ & $68.3$/$4371$~ms & $52.21$/$61.03$ \\
      \midrule
      \rowcolor{oursrow}\textbf{Ours V1} (PnP-Rx) & \textbf{0.48M} & $21.57$ (rx) & $0.23$~ms & $56.28$ \\
      \rowcolor{oursbest}\textbf{Ours V2} (Seq/Dist) & $10.30$M & $70.94$ / $42.49$ & \textbf{0.22~ms} & $67.73$ \\
      \rowcolor{oursbest}\textbf{Ours V3} (Batched) & $10.30$M & $72.44$ / $\mathbf{38.82}$ & $0.84$~ms & $\mathbf{68.51}$ \\
      \bottomrule
    \end{tabular}%
    }
    \end{center}
  \end{minipage}
\end{table*}

\subsection{Component Ablations, Theorem Audit, and Latency}
\label{sec:exp-ablation}

Table~\ref{tab:ablation} dissects every mechanism.
\textbf{(1)~Dual-stream synergy:} On the canvas head alone, $\mathbf{S}_{\mathrm{sym}}$ lifts Noisy AP@0.7 by $+4.81$ ($54.57\!\to\!59.39\%$, $p\!=\!4.96\!\times\!10^{-5}$) and $M\!=\!32$ tokens add $+2.62$ ($62.01\%$, $19\text{W-}0\text{L}$); dropping $\mathbf{S}_{\mathrm{sym}}$ from Dual V2 loses $-1.05$~pp ($66.54\%$), while canvas gradients lift Set-only $+12.18$~pp over V1 ($68.64\%$ vs.\ $56.46\%$). Calibrating $(\alpha_{\mathrm{ego}}\!=\!0.25, \alpha_{\mathrm{blind}}\!=\!0.15, \tau_{\mathrm{nov}}\!=\!0.50)$ on \texttt{validate} lifts Dual-Stream to \textbf{$84.30\%/69.02\%$ (V2)} and \textbf{$84.31\%/69.95\%$ (V3)} ($p\!\le\!1.53\!\times\!10^{-5}$), surpassing Set-Only ($+0.38$/$+0.30$, $p\!\le\!0.049$) and reaching \textbf{$72.63\%$} Perfect AP@0.7.
\textbf{(2)~Soft annealing, $\tilde{R}(T_\kappa)$ penalty, and $\mathcal{U}_\delta$/$\delta$ ablation:} Unannealed hard closure inflates rate $+43.3\%$ ($0.72\!\to\!1.03$~KiB) and cuts AP@0.5 by $-1.71$~pp ($p\!=\!3.41\!\times\!10^{-3}$). Adding $\beta_{\mathrm{rate}}\tilde{R}(T_\kappa)$ ($\beta_{\mathrm{rate}}\!=\!0.08/0.20$, Table~\ref{tab:app-theory-closure}) cuts $R_{\mathrm{V2X}}(0,2)$ by $-9.4\%$/$-17.4\%$ ($0.719\!\to\!0.652/0.594$~b) and raises $K\!=\!4$ AP@0.5 ($+0.84$~pp), but sharpens confidence ($\mathrm{ECE}_q$: $0.041\!\to\!0.055$) and trims V3 AP@0.7 ($-1.23$/$-1.05$~pp, $p\!\le\!2.0\!\times\!10^{-3}$), justifying $\beta_{\mathrm{rate}}\!=\!0$. Under tight caps $K\!\in\!\{2,\dots,16\}$ (Figure~\ref{fig:theory-rd}b), $\mathbf{1}[\mathcal{A}_\delta]$ drives $+2.19$/$+3.45$/$+3.22$~pp AP@0.7 ($K\!=\!2/4/8$, $p\!\le\!4.1\!\times\!10^{-3}$ for $K\!\le\!4$; $\delta\!=\!0\!\to\!1$ captures $+3.46$~pp at $K\!=\!4$, $\delta\!=\!1\!\to\!2$ differs in $2.66\%$ R3 frames), $|\Delta_2|$ lifts AP@0.5 over core+$c$ ($+0.29$/$+0.33$/$+0.41$~pp, $p\!\le\!0.011$ at $K\!\le\!4$), and at $M\!=\!32$ core+$c$ and $\mathcal{U}_2$ tie ($0\text{W-}0\text{L-}19\text{T}$).
\textbf{(3)~Theorem closure, BA operating points, and latency:} Dropping velocity or Neural-$\mathrm{SE}(2)$ ($0.8$~m) loses $-4.69$ and $-18.84$~pp. Zero-temperature closure achieves \textbf{$0/2{,}666$ monotonicity} and \textbf{$0/39{,}450$ $\delta=1$ anti-exchange violations} ($97.9\%$ $\mathrm{Ess}_2$, $99.97\%$ Mech.~1, BA error $7.0\!\times\!10^{-5}$~b, $91.97\%$ $g_\phi$/R2). Overlaying $K$-truncation operating points onto the $966$-frame BA bound $R_{\mathrm{V2X}}(D,2)$ (Figure~\ref{fig:theory-rd}a) shows $\mathcal{U}_2$ dominates $\delta\!=\!0$ ($-40.9\%$ $D$, $-9.0\%$ $R$ at $K\!=\!8$; secant $144.6$ vs.\ BA tangent $167.8$~b/$D$), with $D\!=\!0$ gap ($2.788\!-\!1.967$) matching $\mathbb{E}[h_2(P_2)]\!=\!0.821$~b; inverted price $\lambda^*(M)$ ($2{,}627$ frames, Figure~\ref{fig:theory-rd}c) plateaus at $M\!=\!32$ ($5.90\!\to\!4.56\!\times\!10^{-6}$~b$^{-1}$), explaining the AP plateau. Vectorized splatting cuts V3 splat+head from $28.15$ to \textbf{$10.85$~ms}, yielding \textbf{$32.84$~ms ($30.4$~Hz)} Set V2, \textbf{$35.55$~ms ($28.1$~Hz)} Set V3, and \textbf{$49.12$~ms ($20.4$~Hz)} Dual V3 ($0.22$--$0.84$~ms DSRC; Table~\ref{tab:latency}).

%% file: sections/related_work.tex
\section{Related Work}
\label{sec:related}

\paragraph{Communication-efficient cooperative 3D perception.}
Early and late fusion exchange raw sweeps or boxes \cite{cooper2019}, trading bandwidth against pose-noise fragility. Intermediate fusion aggregates BEV features via maxout \cite{fcooper2019}, ConvGRUs \cite{v2vnet2020}, distillation \cite{disconet2021}, self-attention \cite{opv2v2022}, axial transformers \cite{cobevt2023}, and heterogeneous transformers \cite{v2xvit2022,v2xvitv2_2025}. To cut rate, Who2com/When2com gate links \cite{who2com2020,when2com2020}, Where2comm selects salient cells \cite{where2comm2022}, CodeFilling uses VQ codebooks \cite{vqvae2017,codefilling2024}, CORE/UMC reconstruct compressed grids \cite{core2023,umc2023}, and CoSDH/SparseAlign use supply--demand masks or pillar queries \cite{cosdh2025,sparsealign2025}. V2X-NeSy replaces heuristic saliency with deductive indispensability, removing the $O(N_r H W)$ bitmap floor, duplicates, and Eulerian smearing.

\paragraph{Latency, pose drift, heterogeneity, and deductive rate--distortion.}
SyncNet \cite{syncnet2022}, How2comm \cite{how2comm2023}, ERMVP \cite{ermvp2024}, and Traf-Align \cite{trafalign2025} predict flow against lag, CoAlign \cite{coalign2023} optimizes pose graphs against drift, and HEAL \cite{heal2024} aligns heterogeneous sensors via backward training; V2X-NeSy unifies all three at kilobyte rates across $40$/$300$-beam \texttt{PointPillars} $\leftrightarrow$ \texttt{SECOND} trunks \cite{pointpillars2019,second2018}. Unlike classical MSE Wyner--Ziv coding \cite{shannon1948,slepian1973,wyner1976,cover2006,blahut1972,arimoto1972}, we build on closure-fidelity coding \cite{xu2026rate} and calibrated confidences \cite{guo2017calibration} for an ego-conditioned deductive core cutting source entropy by $75.0\%$ at zero distortion.

%% file: sections/conclusion.tex
\section{Conclusion and Limitations}
\label{sec:conclusion}

We presented \textbf{V2X-NeSy}, an end-to-end neuro-symbolic framework that shifts cooperative 3D perception from redundant Eulerian feature-map sharing to ego-conditioned deductive-core rate--distortion coding. Guided by Ego's $10$~Hz beacon ($0$ extra RTT), collaborators align delay and pose drift locally via causal kinematics and purely geometric Neural-$\mathrm{SE}(2)$, prune ego-derivable and duplicate detections via annealed soft closure, and transmit $40$-B core propositions plus optional $68$-B INT8 tokens with zero spatial bitmap overhead.

Spanning plug-and-play cross-backbone cooperation (\textbf{V1}, $0.48$M params), sub-kilobyte detection (\textbf{V2}, $0.61$--$0.72$~KiB), and residual refinement (\textbf{V3}, $2.22$--$2.80$~KiB), V2X-NeSy outperforms nine end-to-end baseline families across V2XSet and heterogeneous DAIR-V2X-C under delays, pose drift, and $1{,}500$-B MTU erasure while matching $14.1$~MiB dense fusion on ideal links at $20$--$30$~Hz.

\paragraph{Limitations and future work.}
Three boundaries remain open.
First, candidate filtering at $\tau_{\mathrm{cand}}=0.16$ can miss extreme far-range vehicles with only $1$--$2$ LiDAR hits (Figure~\ref{fig:theory-rd}d); adding a sparse background fallback for unmodeled obstacles is a promising hybrid extension.
Second, our rigid-body visibility rules target LiDAR-sensed vehicles; extending deductive-core coding to vulnerable road users (pedestrians, cyclists) and camera-only agents requires non-rigid primitives and depth uncertainty models.
Third, bursty correlated 5G-NR-V2X fading, learned cross-beam adapters for V3 residual tokens on heterogeneous LiDARs, and Byzantine-resilient cryptographic authentication remain key steps toward open-road deployment.

\clearpage
\section*{AI Use Statement}

Large language models were used solely for editorial polishing of the manuscript text and formatting verification; all research ideation, theoretical proofs, algorithm design, experiments, and analyses were conducted and verified by the authors, who take full responsibility for the entire content of the paper.

\section*{Impact Statement}

This paper advances communication-efficient multi-agent machine learning for cooperative autonomous driving perception. Enabling reliable occluded 3D vehicle detection at sub-kilobyte to few-kilobyte payloads per frame with calibrated spatial uncertainties can help mitigate blind-spot intersection collisions without saturating shared vehicular wireless spectrum. Safety-critical deployment nevertheless requires defenses against spoofed V2X broadcasts; while Rule~R0 free-space falsification rejects phantom objects inside Ego's unobstructed line of sight, cryptographic V2X authentication and Byzantine-resilient multi-agent consensus remain essential before open-road deployment.

%% file: sections/appendix.tex
\appendix
\onecolumn

\section*{\Large Appendix}

\section{Notation Summary and Complete Theoretical Proofs}
\label{app:proofs}

To ensure self-contained mathematical clarity without symbol overloading, Table~\ref{tab:notation} summarizes all symbols used across the main text and appendix.

\begin{table}[ht]
  \caption{Summary of mathematical notation in V2X-NeSy.}
  \label{tab:notation}
  \begin{center}
  \resizebox{\textwidth}{!}{%
  \begin{tabular}{ll}
    \toprule
    Symbol & Definition \\
    \midrule
    $e,\; \mathcal{A}_r,\; N_r$ & Ego receiver agent, set of in-range remote collaborators ($R_{\mathrm{com}}=70$~m), and $|\mathcal{A}_r|$ \\
    $\Delta t_i,\; \tilde{\boldsymbol{\xi}}_i$ & Asynchronous communication delay $t_e - t_i \ge 0$ and noisy 6-DoF pose of collaborator $i$ \\
    $\mathbf{B}_i \in \mathbb{R}^{C\times H\times W}$ & Single-agent BEV feature map extracted by backbone ($C=256$) \\
    $\mathcal{E} = \mathcal{S}_e \cup \{s_e^{\mathrm{occ}}\}$ & Ego local context: ego propositions $\mathcal{S}_e$ plus $360$-byte $180$-sector polar occlusion fan $s_e^{\mathrm{occ}}$ \\
    $\mathcal{S} = \bigcup_{i\in\mathcal{A}_r} \mathcal{S}_i$ & Finite set of aligned candidate remote propositions at synchronized timestamp $t_e$ \\
    $s = \langle \mathcal{B}, \mathcal{B}^{\mathrm{vis}}, \mu, c, \boldsymbol{\Sigma}\rangle$ & Proposition tuple: 3D box $\mathcal{B}$, visible envelope, completeness $\mu\in[0,1]$, confidence $c\in(0,1]$, $2\times 2$ covariance \\
    $P_O(s) = c(s)/\sum_{s'\in\mathcal{S}} c(s')$ & Confidence-induced deductive source distribution on probability simplex $\Delta(\mathcal{S})$ \\
    $T_{\mathcal{E}}^\delta(\mathcal{T})$ & Deterministic ego-conditioned $\delta$-step geometric deductive closure ($\delta\in\{0,1,2\}$) \\
    $\mathcal{A}_{\mathcal{E},\delta},\; \mathcal{J}_{\mathcal{E},\delta}$ & Unique $\delta$-step irredundant core $\mathcal{A}_{\mathcal{E},\delta}\subseteq\mathcal{S}$ and derivable redundant complement $\mathcal{S}\setminus\mathcal{A}_{\mathcal{E},\delta}$ \\
    $P_\delta,\; \pi_\delta$ & Surviving core probability mass $P_O(\mathcal{A}_{\mathcal{E},\delta})$ and normalized core distribution $P_O(\cdot\mid\mathcal{A}_{\mathcal{E},\delta})$ \\
    $\Delta_\delta(s)$ & Unique deductive leverage set $T_{\mathcal{E}}^\delta(\mathcal{S})\setminus T_{\mathcal{E}}^\delta(\mathcal{S}\setminus\{s\})$ of core statement $s\in\mathcal{A}_{\mathcal{E},\delta}$ \\
    $T_\kappa,\; P_\phi(s'\vdash_1 s; T_\kappa)$ & Soft-closure annealing temperature and differentiable pairwise entailment probability \\
    $K,\; M$ & Optional runtime packet budgets on core propositions ($40$~B each) and residual tokens ($68$~B each) \\
    $N_{\mathrm{cl}},\; \mathcal{C}_k,\; \boldsymbol{\Lambda}_{\mathrm{fuse}}$ & Connected vehicle cluster count, $k$-th cluster ($\mathcal{E}_k\cup\mathcal{S}_k$), and fused precision $\sum_{m\in\mathcal{C}_k}\boldsymbol{\Sigma}_m^{-1}$ \\
    $\mathcal{P}_i(t_i),\; \mathbf{v}_m,\; \mathbf{p}_m$ & Raw LiDAR sweep of agent $i$, causal $2$-frame velocity, and extrapolated $2$D center at $t_e$ \\
    $\mathbf{S}_{\mathrm{sym}}\in\mathbb{R}^{8\times H\times W},\; \mathbf{S}_{\mathrm{tok}}\in\mathbb{R}^{64\times H\times W}$ & Zero-extra-byte symbolic Gaussian core field and aggregated Lagrangian residual canvas \\
    \bottomrule
  \end{tabular}%
  }
  \end{center}
\end{table}

\subsection{Verification of Tarski Closure, Tag-Seeded Non-Confusability, and Proof of \texorpdfstring{Theorem~\ref{thm:core-rd} and Corollary~\ref{cor:priority}}{Theorem 2.2 and Corollary 2.4}}

\begin{proposition}[Verification of Structural Deductive Axioms]
\label{prop:axioms}
Let $\{\mathcal{C}_k\}_{k=1}^{N_{\mathrm{cl}}}$ be the unique connected-component partition of the spatial association graph on $\mathcal{E}\cup\mathcal{S}$ after Rule~R0 free-space filtering, and let $\widehat{\mathcal{S}}_k = T_{\mathcal{E}_k}^2(\mathcal{S}_k)$ denote the cluster-wise closure vocabulary. Then for each depth $\delta\in\{0,1,2\}$:
\begin{enumerate}
  \item \textbf{Extensivity and monotonicity:} For any subsets $\mathcal{T}_1 \subseteq \mathcal{T}_2 \subseteq \mathcal{S}$, $\mathcal{E}\cup\mathcal{T}_1 \subseteq T_{\mathcal{E}}^\delta(\mathcal{T}_1) \subseteq T_{\mathcal{E}}^\delta(\mathcal{T}_2)$, and $T_{\mathcal{E}}^0(\mathcal{T}) \subseteq T_{\mathcal{E}}^1(\mathcal{T}) \subseteq T_{\mathcal{E}}^2(\mathcal{T})$.
  \item \textbf{Bounded DAG closure invariance and essential-set equivalence:} Within each cluster $\mathcal{C}_k$, strict tie-breaking on $(\mathbf{1}[\mu(s)\ge 0.5],\, c(s),\, \mathrm{id}(s))$ makes unary dominance $\vdash_1$ an acyclic strict partial order, which satisfies anti-exchange ($p\in T_{\mathcal{E}}^1(\mathcal{A}\cup\{q\})$ and $q\in T_{\mathcal{E}}^1(\mathcal{A}\cup\{p\})$ is impossible for distinct $p,q\notin T_{\mathcal{E}}^1(\mathcal{A})$). Consequently, at $\delta=1$ the canonical deletion scan strictly equals the order-independent essential set $\mathcal{A}_{\mathcal{E},1} = \mathrm{Ess}_1(\mathcal{S})$. Moreover, Rule~R3 accepts only strictly partial views ($\mu(s_1)<0.5,\,\mu(s_2)<0.5$) and synthesizes full rigid-body envelopes ($\mu=1$) with $c_{12} > \max(c(s_1), c(s_2))$, which cannot trigger further R3 steps. Because each canonical deletion step $\mathcal{A}_{t-1}\to \mathcal{A}_t = \mathcal{A}_{t-1}\setminus\{s_t\}$ explicitly checks full $\delta$-step closure invariance $T_{\mathcal{E}}^\delta(\mathcal{A}_{t-1}\setminus\{s_t\}) = T_{\mathcal{E}}^\delta(\mathcal{A}_{t-1})$ (without relying on unbounded transitive chaining across $\epsilon$-tolerant geometric containment $\subseteq_\epsilon$), telescoping along $\mathcal{A}_0=\mathcal{S}\supset\dots\supset \mathcal{A}_m=\mathcal{A}_{\mathcal{E},\delta}$ guarantees exact closure preservation $T_{\mathcal{E}}^\delta(\mathcal{A}_{\mathcal{E},\delta}) = T_{\mathcal{E}}^\delta(\mathcal{S})$ and $\mathcal{A}_{\mathcal{E},2}\subseteq\mathcal{A}_{\mathcal{E},1}\subseteq\mathcal{A}_{\mathcal{E},0}=\mathcal{S}$ (with $\mathcal{A}_{\mathcal{E},2}=\mathrm{Ess}_2(\mathcal{S})$ whenever no cluster contains three pairwise-complementary partial views).
  \item \textbf{Disjoint zero-distortion reconstruction sets (Non-confusable core):} For any distinct surviving core propositions $a \neq a' \in \mathcal{A}_{\mathcal{E},\delta}$, define their zero-distortion reconstruction sets $\Gamma_0^{(\delta)}(a) := \{\hat{s}\in T_{\mathcal{E}}^\delta(\mathcal{S}) : d_{\mathrm{V2X}}^{(\delta)}(a,\hat{s}) = 0\}$. Then $\Gamma_0^{(\delta)}(a)\cap\Gamma_0^{(\delta)}(a') = \emptyset$.
\end{enumerate}
\end{proposition}

\begin{proof}
Items 1 and 2 follow directly from the cluster-decomposable definition $T_{\mathcal{E}}^\delta(\mathcal{T}) = \bigsqcup_{k=1}^{N_{\mathrm{cl}}} T_{\mathcal{E}_k}^\delta(\mathcal{T}_k)$: adding premises never invalidates an existing geometric coverage $\mathcal{B}^{\mathrm{vis}}(s)\subseteq_\epsilon\mathcal{B}^{\mathrm{vis}}(s')$ or confidence inequality $c(s')\ge c(s)$, and because $\delta=2$ includes all $\delta=1$ derivations plus R3 syntheses, any statement removable at $\delta=1$ remains removable in the exact same canonical scan at $\delta=2$, giving $\mathcal{A}_{\mathcal{E},2}\subseteq\mathcal{A}_{\mathcal{E},1}\subseteq\mathcal{S}$.

For Item~3, consider two distinct core elements $a\neq a'\in\mathcal{A}_{\mathcal{E},\delta}$.
\emph{Case 1:} $a\in\mathcal{C}_k$ and $a'\in\mathcal{C}_{k'}$ belong to distinct physical vehicle clusters ($k\neq k'$). Any admissible reconstruction $\hat{s}\in\widehat{\mathcal{S}}_m$ carries physical cluster tag $m$. Replacing $a\in\mathcal{C}_k$ by $\hat{s}$ leaves all clusters $j\neq k,m$ unchanged; to achieve $d_{\mathrm{V2X}}^{(\delta)}(a,\hat{s})=0$, $T_{\mathcal{E}_k}^\delta((\mathcal{S}_k\setminus\{a\})\cup(\{\hat{s}\}\cap\widehat{\mathcal{S}}_k))$ must equal $T_{\mathcal{E}_k}^\delta(\mathcal{S}_k)$. Because $a\in\mathcal{A}_{\mathcal{E},\delta}$ is irredundant, $a\notin T_{\mathcal{E}_k}^\delta(\mathcal{S}_k\setminus\{a\})$, forcing $\hat{s}\in\widehat{\mathcal{S}}_k$. By symmetry, $\Gamma_0^{(\delta)}(a')\subseteq\widehat{\mathcal{S}}_{k'}$, and $\widehat{\mathcal{S}}_k\cap\widehat{\mathcal{S}}_{k'}=\emptyset$.
\emph{Case 2:} $a, a'\in\mathcal{C}_k$ belong to the same physical vehicle cluster (which arises only when $a$ and $a'$ are strictly partial views, $\mu(a),\mu(a')<0.5$, exposing complementary visible faces not covered by $\mathcal{E}_k$). In our tag-seeded distributed reconstruction alphabet (Remark~\ref{rem:two-mech}), admissible online symbols are single-agent propositions tagged by their source view $\hat{s}\in\mathcal{S}_k$ (excluding centralized cross-sender R3 composites $\hat{s}_{aa'}$ that cannot be pre-synthesized in $1$-hop V2X). Suppose toward a contradiction that some $\hat{s}\in\Gamma_0^{(\delta)}(a)\cap\Gamma_0^{(\delta)}(a')$ existed in $\mathcal{S}_k$. Zero distortion for $a$ requires $a\in T_{\mathcal{E}_k}^\delta((\mathcal{S}_k\setminus\{a\})\cup\{\hat{s}\})$ despite $a\notin T_{\mathcal{E}_k}^\delta(\mathcal{S}_k\setminus\{a\})$, which forces $\hat{s}$ to dominate $a$ (covering $a$'s unique visible faces with $c(\hat{s})\ge c(a)$); symmetrically $\hat{s}$ must cover $a'$'s complementary faces with $c(\hat{s})\ge c(a')$, making $\hat{s}$ a full-coverage observation already in $\mathcal{S}_k$ that strictly dominates both $a$ and $a'$ under R1/R2. Both $a$ and $a'$ would then have been deleted in the canonical scan—contradicting $a,a'\in\mathcal{A}_{\mathcal{E},\delta}$. Thus $\Gamma_0^{(\delta)}(a)\cap\Gamma_0^{(\delta)}(a')=\emptyset$.
\end{proof}

\begin{figure}[ht]
  \centering
  \includegraphics[width=\textwidth]{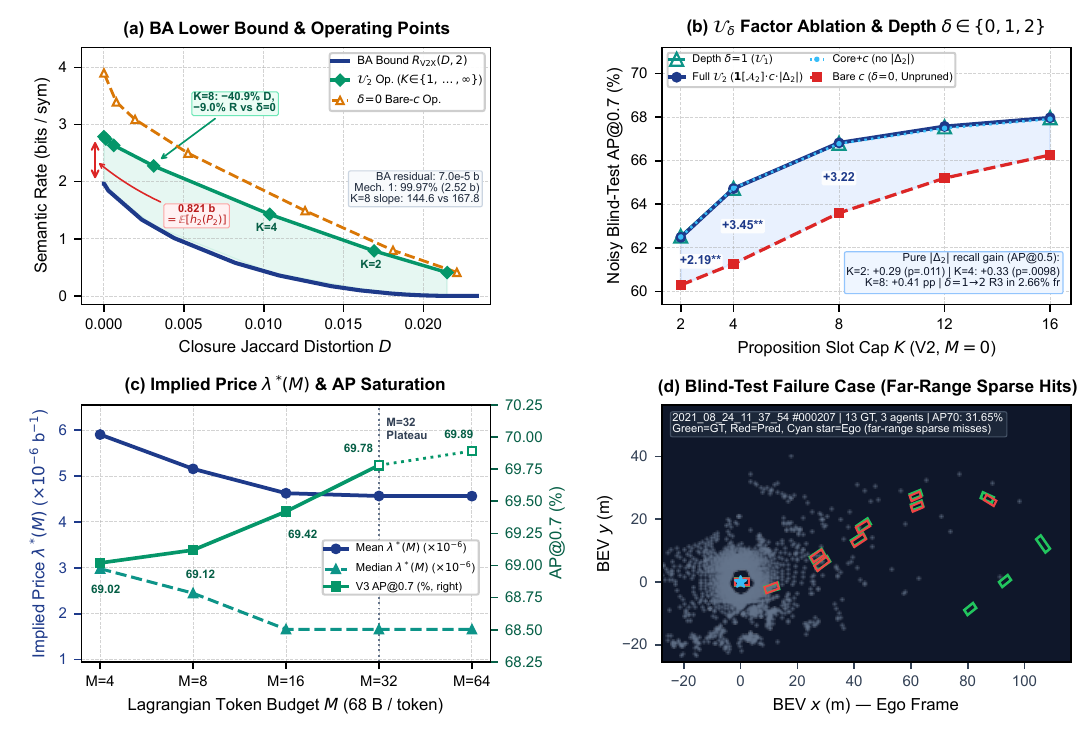}
  \caption{\textbf{Real blind-test rate--distortion operating-point closure, priority factor ablation, Lagrangian price saturation, and failure boundary.}
  \textbf{(a)}~Exact Blahut--Arimoto bound $R_{\mathrm{V2X}}(D,2)$ ($966$ multi-agent blind-test frames, mean residual $7.0\times 10^{-5}$~b) overlaid on identical $(D,R)$ coordinates with deterministic $K$-truncation operating points: $\mathcal{U}_2$ strictly dominates unpruned $\delta=0$ ($-40.9\%$ $D$, $-9.0\%$ $R$ at $K=8$; empirical secant $144.6$ vs.\ BA tangent $167.8$~b/$D$), and the $D=0$ gap ($2.788 - 1.967 = 0.821$~b) equals exact frame-averaged fallback event entropy $\mathbb{E}[h_2(P_2)]$.
  \textbf{(b)}~Three-factor priority ablation ($\mathcal{U}_2 = \mathbf{1}[\mathcal{A}_2]\cdot c\cdot|\Delta_2|$) and depth spectrum $\delta\in\{0,1,2\}$ under tight uplink caps $K\in\{2,4,8,12,16\}$ ($2{,}796$ noisy blind-test sequences, \texttt{seed=2027}): $\mathbf{1}[\mathcal{A}_\delta]$ drives $+2.19$/$+3.45$/$+3.22$~pp AP@0.7 ($K=2/4/8$; $^{**}p\le 4.1\times 10^{-3}$), while $|\Delta_2|$ independently lifts AP@0.5 recall ($+0.29$/$+0.33$/$+0.41$~pp, $p\le 0.011$ at $K\le 4$).
  \textbf{(c)}~Corollary~\ref{cor:priority} implied marginal token price $\lambda^*(M)$ across $2{,}627$ multi-agent blind-test frames saturates sharply at $M=32$ ($5.90\to 4.56\times 10^{-6}$~b$^{-1}$; median $2.98\to 1.66\times 10^{-6}$), aligning directly with the V3 blind-test AP@0.7 plateau ($M=64$ dashed extension, $+0.11$~pp in Table~\ref{tab:main-v2xset}).
  \textbf{(d)}~Authentic blind-test failure case (\texttt{2021\_08\_24\_11\_37\_54}, frame \texttt{000207}, $13$ GT, $3$ agents, V3-Cal AP@0.7 $31.65\%$): extreme far-range vehicles with sparse LiDAR hits fail local candidate formation ($\tau_{\mathrm{cand}}=0.16$).}
  \label{fig:theory-rd}
\end{figure}

\begin{proof}[Proof of Theorem~\ref{thm:core-rd} and Corollary~\ref{cor:priority}]
By Proposition~\ref{prop:axioms}, for every redundant proposition $j\in\mathcal{J}_{\mathcal{E},\delta}$, $\mathcal{S}\setminus\{j\}$ already entails $T_{\mathcal{E}}^\delta(\mathcal{S})$ within $\delta$ steps. Consequently, for every admissible reconstruction $\hat{s}\in T_{\mathcal{E}}^\delta(\mathcal{S})$, $(\mathcal{S}\setminus\{j\})\cup\{\hat{s}\}$ has identical $\delta$-step closure $T_{\mathcal{E}}^\delta(\mathcal{S})$, yielding $d_{\mathrm{V2X}}^{(\delta)}(j,\hat{s})\equiv 0$. Splitting the rate--distortion objective $I(\mathsf{S};\widehat{\mathsf{S}})$ across the event $\{\mathsf{S}\in\mathcal{A}_{\mathcal{E},\delta}\}$ (probability $P_\delta$) and $\{\mathsf{S}\in\mathcal{J}_{\mathcal{E},\delta}\}$ (probability $1-P_\delta$, zero distortion for any deterministic default symbol $\hat{s}_0\in\mathcal{E}$), Theorem~3.16 of \citet{xu2026rate} applies verbatim to yield $R_{\mathrm{V2X}}(D,\delta)=P_\delta R^{(\mathcal{A}_\delta)}(D/P_\delta)$ (with exact equality wherever $\mathcal{A}_{\mathcal{E},\delta}=\mathrm{Ess}_\delta(\mathcal{S})$, and an achievable upper bound otherwise). Furthermore, because $\Gamma_0^{(\delta)}(a)$ are pairwise disjoint across $a\in\mathcal{A}_{\mathcal{E},\delta}$ (Proposition~\ref{prop:axioms}, Item~3), the zero-distortion confusability hypergraph on $\mathcal{A}_{\mathcal{E},\delta}$ has no multi-vertex hyperedges, so its hypergraph entropy equals Shannon entropy $H(\pi_\delta)$, giving $R_{\mathrm{V2X}}(0,\delta)=P_\delta H(\pi_\delta)$.

To verify rate monotonicity $R_{\mathrm{V2X}}(0,2)\le R_{\mathrm{V2X}}(0,1)\le R_{\mathrm{V2X}}(0,0)$ algebraically, write $\mathcal{A}_\delta:=\mathcal{A}_{\mathcal{E},\delta}$ and let $\mathcal{A}_2\subseteq\mathcal{A}_1$ with masses $0 < P_2 \le P_1$ (if $P_2=0$, $R_{\mathrm{V2X}}(0,2)=0\le R_{\mathrm{V2X}}(0,1)$ trivially), $q := P_2/P_1\in(0,1]$, and $\mathcal{B}:=\mathcal{A}_1\setminus\mathcal{A}_2$. Applying Shannon's grouping property to $\pi_1$ partitioned into $(\mathcal{A}_2, \mathcal{B})$ gives
\begin{equation}
  H(\pi_1) = h_2(q) + q\,H(\pi_2) + (1-q)\,H(\pi_{\mathcal{B}}) \ge q\,H(\pi_2) = \frac{P_2}{P_1}\,H(\pi_2),
\end{equation}
since binary entropy $h_2(q)\ge 0$ and $(1-q)H(\pi_{\mathcal{B}})\ge 0$. Multiplying both sides by $P_1>0$ yields $P_1 H(\pi_1)\ge P_2 H(\pi_2)$, i.e., $R_{\mathrm{V2X}}(0,1)\ge R_{\mathrm{V2X}}(0,2)$ (and identically $H(P_O)=R_{\mathrm{V2X}}(0,0)\ge R_{\mathrm{V2X}}(0,1)$). Operationally, deeper deduction enlarges the admissible zero-distortion closure set, so the optimal rate cannot increase. Numerically, across all $2{,}666$ multi-agent blind-test frames of V2XSet ($N_r\!\ge\!1$ out of $2{,}834$), $R_{\mathrm{V2X}}(0,2)\le R_{\mathrm{V2X}}(0,1)\le H(P_O)$ holds with \textbf{zero violations ($0/2{,}666$)}, and across $514$ real multi-agent validation frames ($4{,}112$ $(\text{frame},\beta)$ Blahut--Arimoto evaluations; Figure~\ref{fig:theory-rd}a), the core-factorization residual stays below $3.1\times 10^{-4}$~bits ($<1.5\times 10^{-7}$~bits on high-iteration sweeps).

Finally, under packet erasure/truncation where untransmitted propositions fall back to Ego's local context $\hat{s}_0\in\mathcal{E}$, $T_{\mathcal{E}}^\delta((\mathcal{S}\setminus\{s\})\cup\{\hat{s}_0\}) = T_{\mathcal{E}}^\delta(\mathcal{S}\setminus\{s\}) \subseteq T_{\mathcal{E}}^\delta(\mathcal{S})$. Hence the single-symbol erasure distortion is $d_\delta(s) = 1 - |T_{\mathcal{E}}^\delta(\mathcal{S}\setminus\{s\})|/|T_{\mathcal{E}}^\delta(\mathcal{S})| = |\Delta_\delta(s)|/|T_{\mathcal{E}}^\delta(\mathcal{S})|$, which vanishes iff $s\in\mathcal{J}_{\mathcal{E},\delta}$. Multiplying by $P_O(s)=c(s)/\sum_{s'}c(s')$ gives marginal expected distortion reduction
\begin{equation}
  P_O(s)\, d_\delta(s) = \frac{1}{\bigl(\sum_{s'\in\mathcal{S}} c(s')\bigr)\, |T_{\mathcal{E}}^\delta(\mathcal{S})|}\cdot \mathbf{1}\!\left[s\in\mathcal{A}_{\mathcal{E},\delta}\right]\cdot c(s)\cdot |\Delta_\delta(s)|,
\end{equation}
establishing Corollary~\ref{cor:priority} and its exact Lagrangian duality: for constant token cost $b_{\mathrm{tok}}=544$~bits ($68$~B), selecting $\{s : P_O(s)d_\delta(s) > \lambda b_{\mathrm{tok}}\}$ traces the identical Pareto ordering as top-$M$ selection by $\mathcal{U}_\delta(s;\mathcal{E})$. Furthermore, taking $\lim_{T_\kappa\to 0^+}\sigma(g_\phi(s'\vdash s)/T_\kappa) = \mathbf{1}[g_\phi(s'\vdash s)>0]$ in Equation~\eqref{eq:soft-closure} recovers exact binary survival $q_{\mathrm{keep}}(s;0^+)=\mathbf{1}[s\in\mathcal{A}_{\mathcal{E},2}^{(\phi)}]$ for the deterministic monotone bounded-DAG deductive system induced by the learned scalar parameters $\phi$, preserving zero approximation gap to Theorem~\ref{thm:core-rd}.
\end{proof}

\begin{table}[ht]
  \caption{Theory--algorithm closure audit on V2XSet noisy blind test ($2{,}796$ causal sequences): \textbf{Top:} three-factor priority ablation of $\mathcal{U}_\delta=\mathbf{1}[\mathcal{A}_{\mathcal{E},\delta}]\cdot c\cdot|\Delta_\delta|$ and depth spectrum $\delta\in\{0,1,2\}$ (\texttt{seed=2027}) across tight proposition caps $K$ (V2, $M=0$) and honest token saturation boundary $M\in\{8,32\}$. \textbf{Middle:} same-coordinate $(D(K), R_{\mathrm{op}}(K))$ operating points vs.\ exact BA bound $R_{\mathrm{V2X}}(D,2)$ under the deterministic geometric rule engine ($966$ frames with $|\mathcal{S}|\le 45$, $c\ge 0.22$). \textbf{Bottom:} controlled end-to-end training ablation of the differentiable dual-factor soft rate penalty $\beta_{\mathrm{rate}}\tilde{R}(T_\kappa)$ (\texttt{seed=2027}), reporting zero-temperature learned-core rate $R_{\mathrm{V2X}}^{(\phi)}(0,2)$ across all $2{,}630$ unfiltered multi-agent frames.}
  \label{tab:app-theory-closure}
  \begin{center}
  \setlength{\tabcolsep}{4pt}
  \resizebox{\textwidth}{!}{%
  \begin{tabular}{lcccccc}
    \toprule
    Budget / Config & Bare $c$ ($\delta\!=\!0$) & Depth $\delta\!=\!1$ ($\mathcal{U}_1$) & Core+$c$ ($\mathbf{1}[\mathcal{A}_2]\!\cdot\!c$) & Full $\mathcal{U}_2$ & $\mathcal{U}_2$ vs.\ Bare $c$ (AP50/70, $p$) & Pure $|\Delta_2|$ ($\mathcal{U}_2$ vs.\ Core+$c$) \\
    \midrule
    $K=2$ (V2, $0.50$~KiB) & $74.50$ / $60.29$ & $\mathbf{76.42}$ / $\mathbf{62.54}$ & $76.06$ / $62.50$ & $76.35$ / $62.48$ & $+1.84$/$+2.19$ ($6.5\!\times\!10^{-5}$/$1.6\!\times\!10^{-3}$) & $\mathbf{+0.29}$ AP50 ($p\!=\!.011$); $-0.03$ AP70 \\
    $K=4$ (V2, $0.55$~KiB) & $75.28$ / $61.27$ & $\mathbf{78.50}$ / $64.73$ & $78.09$ / $\mathbf{64.74}$ & $78.42$ / $64.72$ & $+3.14$/$+3.45$ ($2.3\!\times\!10^{-4}$/$4.1\!\times\!10^{-3}$) & $\mathbf{+0.33}$ AP50 ($p\!=\!.0098$); $-0.01$ AP70 \\
    $K=8$ (V2, $0.63$~KiB) & $77.09$ / $63.60$ & $81.28$ / $66.80$ & $80.88$ / $66.78$ & $\mathbf{81.29}$ / $\mathbf{66.82}$ & $+4.20$/$+3.22$ ($1.2\!\times\!10^{-3}$/$.052$) & $+0.41$ AP50 ($p\!=\!.074$); $+0.04$ AP70 \\
    $K=12$ / $16$ (V2) & $78.55$/$65.20$ \textbar{} $79.52$/$66.26$ & $82.37$/$67.55$ \textbar{} $82.87$/$\mathbf{67.97}$ & $82.14$/$67.49$ \textbar{} $82.80$/$67.91$ & $\mathbf{82.40}$/$\mathbf{67.57}$ \textbar{} $\mathbf{82.88}$/$\mathbf{67.97}$ & $+3.85$/$+2.37$ \textbar{} $+3.36$/$+1.71$ & $+0.26$/$+0.08$ \textbar{} $+0.08$/$+0.06$ \\
    Tok $M\!=\!8$ / $32$ (All cores) & $84.28$/$69.32$ \textbar{} $84.31$/$69.82$ & --- & $84.28$/$69.13$ \textbar{} $84.30$/$69.78$ & $84.28$/$69.12$ \textbar{} $84.30$/$69.78$ & $M\!=\!8$: $p\!=\!0.427$ (n.s.) & $M\!=\!32$: $0\text{W-}0\text{L-}19\text{T}$ (exact tie) \\
    \midrule
    BA Overlay ($966$ fr) & $\mathcal{U}_2$ Dist.\ $D(K)$ & $\mathcal{U}_2$ Rate $R_{\mathrm{op}}$ (b) & BA Bound $R_{\mathrm{V2X}}(D,2)$ & Gap to BA (b) & $\delta\!=\!0$ ($D$ / $R_{\mathrm{op}}$ / Gap) & Secant vs.\ BA Tangent (b/$D$) \\
    \midrule
    $K=2$ / $K=4$ & $0.01692$ / $0.01038$ & $0.788$ / $1.428$ & $0.073$ / $0.406$ & $0.715$ / $1.022$ & $0.0181$/$0.80$/$0.76$ \textbar{} $0.0126$/$1.49$/$1.23$ & $97.8$ vs.\ $29.5$ \textbar{} $116.6$ vs.\ $74.2$ \\
    \rowcolor{oursrow}$K=8$ (Knee) & $\mathbf{0.00311}$ ($-40.9\%$) & $\mathbf{2.275}$ ($-9.0\%$) & $1.217$ & $1.058$ & $0.00527$ / $2.499$ / $1.585$ & $\mathbf{144.6}$ vs.\ $\mathbf{167.8}$ \\
    $K=12$ / $\infty$ ($D\!=\!0$) & $0.00062$ / $0.00000$ & $2.636$ / $\mathbf{2.788}$ & $1.762$ / $\mathbf{1.967}$ & $0.874$ / $\mathbf{0.821}\;(=\!\mathbb{E}[h_2(P_2)])$ & $0.0020$/$3.09$/$1.65$ \textbar{} $0.000$/$3.90$/$1.94$ & $223.7$ vs.\ $339.0$ \textbar{} --- \\
    \midrule
    Soft-Rate $\tilde{R}(T_\kappa)$ ($2{,}630$ fr) & $R_{\mathrm{V2X}}^{(\phi)}(0,2)$ (b) & $|\mathcal{A}_2|$ / V2 KiB & $\mathrm{ECE}_q$ / $\mathrm{ECE}_{50}$ & $K\!=\!4$ AP50/70 & Noisy V2 / V3 AP70 ($p$) & Perfect V2 / V3 AP70 \\
    \midrule
    \rowcolor{oursbest}Default ($\beta_{\mathrm{rate}}\!=\!0$, Main) & $0.7194$ ($P_2\!=\!0.266$) & $7.81$ / $0.715$ & $\mathbf{0.0409}$ / $0.0610$ & $78.61$ / $\mathbf{64.86}$ & $\mathbf{68.84}$ / $\mathbf{69.79}$ (ref.) & $\mathbf{71.62}$ / $\mathbf{72.56}$ \\
    Soft-Rate ($\beta_{\mathrm{rate}}\!=\!0.08$) & $0.6517$ ($-9.4\%$) & $7.03$ / $0.693$ & $0.0563$ / $0.0317$ & $78.89$ / $64.15$ & $67.48$ / $68.57$ ($p\!\le\!2.0\!\times\!10^{-3}$) & $69.97$ / $71.01$ \\
    Soft-Rate ($\beta_{\mathrm{rate}}\!=\!0.20$) & $\mathbf{0.5940}$ ($\mathbf{-17.4\%}$) & $\mathbf{6.67}$ / $\mathbf{0.681}$ & $0.0545$ / $\mathbf{0.0315}$ & $\mathbf{79.45}$ / $64.61$ & $67.43$ / $68.75$ ($p\!\le\!1.3\!\times\!10^{-3}$) & $70.17$ / $71.43$ \\
    \bottomrule
  \end{tabular}%
  }
  \end{center}
\end{table}

\section{Inference Pseudocode and Reproducibility Specification}
\label{app:algo}

\begin{algorithm}[ht]
  \caption{V2X-NeSy $1$-Hop Cooperative Inference (Mode~I Independent Unicast \& Mode~II CSMA Overhearing)}
  \label{alg:v2xnesy}
  \begin{algorithmic}[1]
    \STATE {\bfseries Input:} Ego point cloud $\mathcal{P}_e(t_e)$ and periodic $10$~Hz safety beacon $\mathcal{E}(t_e-\Delta t_b)$ ($360$-B polar occlusion fan + compact geometric landmarks, $0$ extra RTT); delayed remote sweeps $\{\mathcal{P}_i(t_i), \tilde{\boldsymbol{\xi}}_i, \Delta t_i\}_{i\in\mathcal{A}_r}$; budgets $(K, M)$ ($M=0$ for V2).
    \STATE {\bfseries Ego Local Grounding:} Extract $\mathbf{B}_e$, local proposals, and current NPG context $\mathcal{E}(t_e)$ (Equation~\eqref{eq:npg}).
    \FOR{each in-range collaborator $i\in\mathcal{A}_r$ \textbf{in parallel ($1$-hop transmission)}}
      \STATE Extract $\mathbf{B}_i$, two-frame causal velocity $\mathbf{v}_m$, NPG propositions $\mathcal{S}_i$, and STE-INT8 body-canonical tokens ($68$~B).
      \STATE {\bfseries Sender-Side Alignment:} Extrapolate $\mathbf{p}_m(t_e)=\mathbf{p}_m(t_i)+\mathbf{v}_m\Delta t_i$ and apply purely geometric Neural-$\mathrm{SE}(2)$ Kabsch registration $(\Delta x_i, \Delta y_i, \Delta\psi_i)$ against Ego's extrapolated beacon landmarks $\widehat{\mathcal{E}}(t_e)$.
      \STATE {\bfseries Sender-Side Core Pruning ($T_\kappa\to 0^+$):} Prune aligned ego-derivable propositions (\texttt{R0+R1}) against $\widehat{\mathcal{E}}(t_e)$ (and overheard \texttt{R2+R3} in Mode~II); transmit surviving $40$-B core propositions and priority-ranked $68$-B INT8 tokens ($0$-B spatial bitmap).
    \ENDFOR
    \STATE {\bfseries Receiver Cross-Agent Core Finalization:} Merge received aligned core sets, finalize cross-sender $\delta=2$ deductive core $\mathcal{A}_{\mathcal{E},2}^{(\phi)}$ (\texttt{R2+R3} in Mode~I) and priorities $\mathcal{U}_2(s;\mathcal{E})$ (Equation~\eqref{eq:priority-score}).
    \STATE {\bfseries Dual-Stream Synthesis:} Fuse cluster propositions via $2\times 2$ precision matrices $\boldsymbol{\Lambda}_{\mathrm{fuse}}=\sum_{m\in\mathcal{C}_k} \boldsymbol{\Sigma}_m^{-1}$ + Set Cross-Attention; if E2E (V2/V3), render $8$-ch $\mathbf{S}_{\mathrm{sym}}$ + batched $(M,64,H,W)$ inverse-splatting aggregated into $\mathbf{S}_{\mathrm{tok}}\in\mathbb{R}^{64\times H\times W}$, apply gated neck (Equation~\eqref{eq:gated-splat}), blend matched set/canvas boxes, and output rotated-NMS 3D boxes.
  \end{algorithmic}
\end{algorithm}

\paragraph{Complete training and evaluation hyperparameters.}
To guarantee effortless reimplementation, all end-to-end models on V2XSet share identical PointPillars voxelization ($0.4\times 0.4\times 4.0$~m voxels over $[-140.8, 140.8]\times[-38.4, 38.4]\times[-3, 1]$~m, producing $48\times 176\times 256$ BEV features at stride $4$, communication range $R_{\mathrm{com}}=70$~m, max $5$ CAVs). Models are trained strictly on the official \texttt{train} split ($33$ scenarios, $6{,}628$ frames) using AdamW (initial learning rate $10^{-3}$ for single-agent warm-start over $12$ epochs, $3\times 10^{-4}$ with cosine annealing and weight decay $10^{-4}$ over $12$--$15$ cooperative end-to-end epochs under mixed asynchronous delays $\Delta t\in[0,200]$~ms and Gaussian pose perturbations $\sigma\in[0,0.3]$~m/deg), with early-stopping checkpoint selection strictly on \texttt{validate} ($597$ causal multi-frame samples) before frozen blind evaluation on \texttt{test} ($19$ unseen scenarios, $2{,}834$ raw frames / $2{,}796$ causal multi-frame sequences). CodeFilling \cite{codefilling2024} uses a $256$-entry, $64$-D VQ codebook ($\beta_{\mathrm{vq}}=0.25$, $1$~B \texttt{uint8} index/cell + $1{,}056$-B sender bitmap + $3\times 3$ information-filling decoder); CoSDH \cite{cosdh2025} uses pillar-occupancy ego demand $D_e=(A_e<0.125)$, learned supply confidence $C_j$, a $c_0=16$ channel bottleneck, max fusion, and $26$-B confidence-aware hybrid late boxes. V2X-NeSy E2E is trained across three independent random seeds ($\{2027, 2028, 2029\}$). On real-world DAIR-V2X-C ($40$-beam vehicle LiDAR + $300$-beam roadside LiDAR over $[-100.8, 100.8]\times[-40, 40]\times[-3.5, 1.5]$~m at fine $0.8$~m anchor resolution, $100\times 252$ BEV grid), we partition the official training set by temporal intersection sequence into $4{,}479$ training pairs (\texttt{train\_sub90}) and $334$ disjoint development pairs (\texttt{dev10}) for checkpoint and calibration selection, holding out the entire official \texttt{val.json} ($1{,}783$ frames) strictly as a blind test set. All experiments run in PyTorch 2.x on NVIDIA A800-80GB PCIe GPUs with deterministic per-frame evaluation seeds (\texttt{PYTHONHASHSEED=0}). For low-latency online inference in \texttt{solve\_and\_refine}, the leverage factor $|\Delta_\delta(s)|$ uses an $O(1)$ cluster-amortized proxy ($|\mathcal{S}_k^{\mathrm{rem}}|/|\mathcal{A}_k|$, plus a $+0.35$ R3 synthesis bonus at $\delta\!=\!2$) that is exact on all single-core clusters; all offline theory audits (Table~\ref{tab:app-theory-closure}, Figure~\ref{fig:theory-rd}) compute exact single-removal closure differences $T_{\mathcal{E}}^\delta(\mathcal{S})\setminus T_{\mathcal{E}}^\delta(\mathcal{S}\setminus\{s\})$.

\section{Extended Statistical Significance, Calibration, Packet Erasure, and Qualitative Diagnostics}
\label{app:extended-tables}

\begin{figure}[ht]
  \centering
  \includegraphics[width=0.96\textwidth]{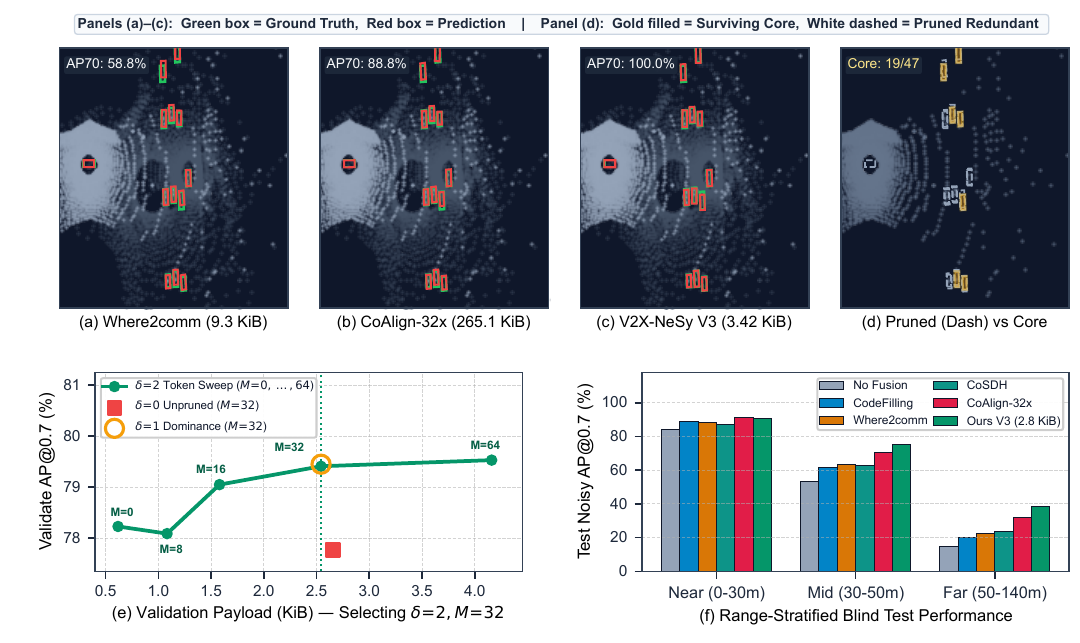}
  \caption{\textbf{Qualitative blind-test BEV comparison and auxiliary diagnostics.}
  \textbf{(a--c)}~Blind intersection (\texttt{2021\_08\_20\_21\_48\_35}, frame \texttt{000084}, $13$ GT in green, predictions in red) at $100$~ms, $0.2$~m/deg: Where2comm ($58.8\%$), CoAlign-32x ($88.8\%$, $265.1$~KiB), and V2X-NeSy V3 ($100.0\%$, $3.42$~KiB).
  \textbf{(d)}~Core pruning $28/47$ redundant remote propositions at zero closure distortion.
  \textbf{(e)}~Validation sweeps ($\delta=2, M=32$).
  \textbf{(f)}~Range-stratified blind-test AP@0.7 across Near ($0$--$30$~m), Mid ($30$--$50$~m), and Far ($50$--$140$~m).}
  \label{fig:qual-diag}
\end{figure}

\begin{figure}[t]
  \centering
  \includegraphics[width=\textwidth]{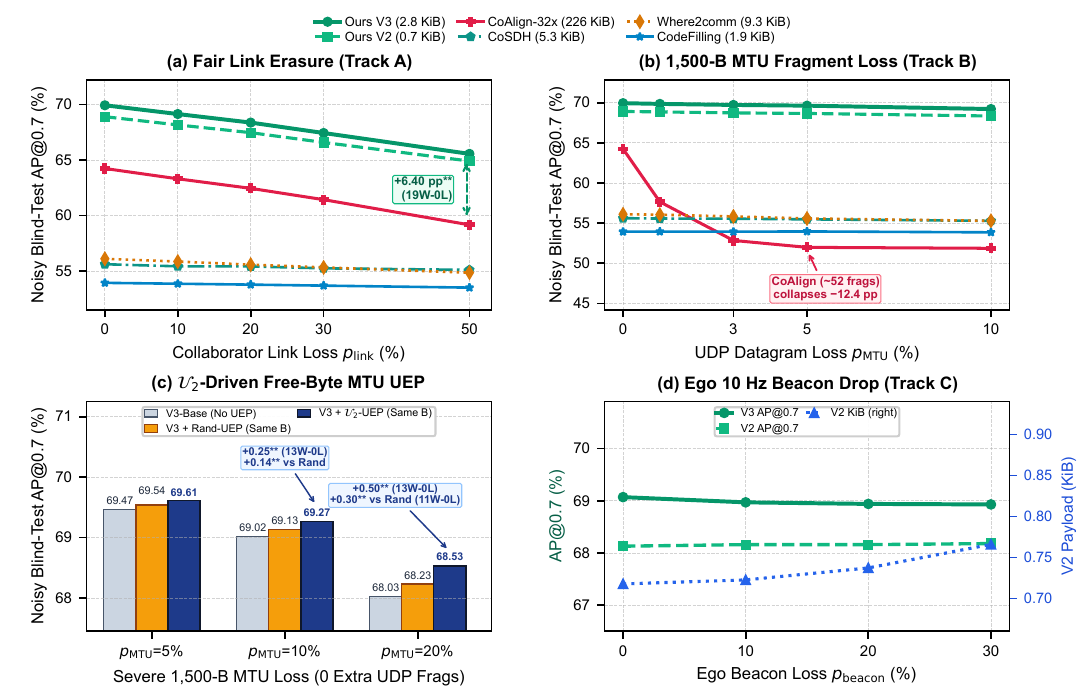}
  \caption{\textbf{Three-track wireless packet erasure, $\mathcal{U}_2$-driven MTU unequal error protection, and beacon drop resilience on V2XSet noisy blind test ($2{,}796$ sequences, $19$ scenarios).}
  \textbf{(a)}~Fair independent collaborator link erasure ($p_{\mathrm{link}}\in[0\%,50\%]$): V2X-NeSy V3 retains $65.56\%$ at $50\%$ loss ($+6.40$~pp over CoAlign, $19\text{W-}0\text{L}$, $p=3.81\times 10^{-6}$).
  \textbf{(b)}~Realistic $1{,}500$-B IEEE~802.11p MTU UDP datagram erasure ($1{,}472$-B payload/datagram): multi-fragment CoAlign (${\sim}52$ fragments/agent) collapses $-12.4$~pp at $p_{\mathrm{MTU}}=5\%$, while single-datagram V2 ($68.66\%$) and progressive-split V3 ($69.63\%$) lead by $+17.65$~pp.
  \textbf{(c)}~$\mathcal{U}_2$-driven free-byte MTU UEP ($p_{\mathrm{MTU}}\in\{5\%,10\%,20\%\}$, piggybacking $\le 3$ top-$\mathcal{U}_2$ $40$-B core replicas into V3's 2nd datagram with $0$ extra UDP fragments): beats no-UEP V3 by $+0.25$/$+0.50$~pp ($13\text{W-}0\text{L}$, $p=2.44\times 10^{-4}$) and byte-matched random UEP by $+0.14$/$+0.30$~pp ($9\text{W-}1\text{L}/11\text{W-}0\text{L}$, $p\le 3.9\times 10^{-3}$).
  \textbf{(d)}~Ego $10$~Hz beacon drop resilience ($p_{\mathrm{beacon}}\in[0\%,30\%]$): graceful $200$-ms extrapolated beacon and $\delta=0$ fallback preserves $68.18\%$ (V2) and $68.93\%$ (V3) AP@0.7 with $<0.05$~KiB payload increase.}
  \label{fig:packet-loss}
\end{figure}

This appendix details the full empirical audits supporting Section~\ref{sec:experiments}: Figure~\ref{fig:qual-diag} illustrates blind-test qualitative BEV reconstructions, core-pruning diagnostics, validation sweeps, and range-stratified AP; Table~\ref{tab:app-sig} reports scenario-cluster bootstrap $95\%$ confidence intervals and exact $2^{19}$ sign-flip tests; Table~\ref{tab:app-hetero} audits single-side probabilistic calibration and $2\times 2$ cross-backbone cooperation on real-world DAIR-V2X-C; Tables~\ref{tab:app-versions} and~\ref{tab:app-protocol-seeds} detail the multi-version deployment spectrum, $1$-hop wireless execution, per-seed trajectories across all baseline sweeps, and receiver CUDA sub-stage latencies; and Figure~\ref{fig:packet-loss} with Table~\ref{tab:app-packet-loss} provide the full three-track wireless packet-erasure and $\mathcal{U}_2$-UEP evaluation.

\begin{table}[ht]
  \caption{Paired statistical significance audit on V2XSet official blind test ($19$ independent scenarios, $2{,}796$ causal multi-frame sequences, \texttt{seed=2027}; $B=2{,}000$ scenario-cluster bootstrap $95\%$ confidence intervals and exact $2^{19}=524{,}288$ two-sided sign-flip permutation $p$-values). Note that $19\text{W-}0\text{L-}0\text{T}$ attains the theoretical minimum two-sided exact $p$-value $2/2^{19}=3.81\times 10^{-6}$; evaluating uncalibrated Default V3 on the $2{,}796$ causal sequences yields $68.33\%$ vs.\ $68.29\%$ on all $2{,}834$ frames in Table~\ref{tab:ablation} ($+0.04$ protocol offset), while $3$-seed means appear in Table~\ref{tab:main-v2xset}.}
  \label{tab:app-sig}
  \begin{center}
  \resizebox{\textwidth}{!}{%
  \begin{tabular}{llcccc}
    \toprule
    Protocol & Paired Comparison (Method A vs.\ Method B) & Payload (KiB)$\downarrow$ & $\Delta$AP@0.5 ($95\%$ CI) & $\Delta$AP@0.7 ($95\%$ CI) & AP@0.7 W-L-T (Exact $p$) \\
    \midrule
    Noisy & \textbf{V2X-NeSy V3-Cal ($M\!=\!32$)} vs.\ CoAlign-32x & \textbf{2.79} vs.\ 226.29 & $\mathbf{+2.43}$ $[+0.48, +6.03]$ & $\mathbf{+5.69}$ $[+4.28, +8.68]$ & $17\text{-}2\text{-}0$ ($3.05\times 10^{-5}$) \\
    Noisy & \textbf{V2X-NeSy V3-Cal ($M\!=\!32$)} vs.\ CoSDH ($K\!=\!64$) & \textbf{2.79} vs.\ 5.33 & $\mathbf{+8.59}$ $[+6.49, +10.94]$ & $\mathbf{+14.33}$ $[+11.66, +17.30]$ & $\mathbf{19\text{-}0\text{-}0}$ ($3.81\times 10^{-6}$) \\
    Noisy & \textbf{V2X-NeSy V3-Cal ($M\!=\!32$)} vs.\ CodeFilling ($K\!=\!64$) & \textbf{2.79} vs.\ 1.86 & $\mathbf{+10.85}$ $[+8.46, +14.35]$ & $\mathbf{+16.01}$ $[+13.44, +19.10]$ & $\mathbf{19\text{-}0\text{-}0}$ ($3.81\times 10^{-6}$) \\
    Noisy & \textbf{V2X-NeSy V3-Cal ($M\!=\!32$)} vs.\ Where2comm ($K\!=\!64$) & \textbf{2.79} vs.\ 9.32 & $\mathbf{+8.21}$ $[+6.00, +10.91]$ & $\mathbf{+13.84}$ $[+11.57, +16.46]$ & $\mathbf{19\text{-}0\text{-}0}$ ($3.81\times 10^{-6}$) \\
    Noisy & \textbf{V2X-NeSy V2-Cal ($M\!=\!0$)} vs.\ CoAlign-32x & \textbf{0.72} vs.\ 226.29 & $\mathbf{+2.44}$ $[+0.57, +6.04]$ & $\mathbf{+4.67}$ $[+3.35, +7.69]$ & $16\text{-}3\text{-}0$ ($2.10\times 10^{-4}$) \\
    Noisy & \textbf{V2X-NeSy V2-Cal ($M\!=\!0$)} vs.\ CoSDH ($K\!=\!64$) & \textbf{0.72} vs.\ 5.33 & $\mathbf{+8.60}$ $[+6.55, +10.99]$ & $\mathbf{+13.30}$ $[+10.62, +16.23]$ & $\mathbf{19\text{-}0\text{-}0}$ ($3.81\times 10^{-6}$) \\
    Noisy & \textbf{V2X-NeSy V2-Cal ($M\!=\!0$)} vs.\ CodeFilling ($K\!=\!64$) & \textbf{0.72} vs.\ 1.86 & $\mathbf{+10.86}$ $[+8.48, +14.39]$ & $\mathbf{+14.98}$ $[+12.40, +18.04]$ & $\mathbf{19\text{-}0\text{-}0}$ ($3.81\times 10^{-6}$) \\
    Noisy & \textbf{V2X-NeSy V3-Cal} vs.\ V3 Default (Val-Cal Gain) & $2.79$ vs.\ $2.79$ & $\mathbf{+1.04}$ $[+0.55, +1.84]$ & $\mathbf{+1.62}$ $[+1.27, +2.31]$ & $18\text{-}1\text{-}0$ ($1.53\times 10^{-5}$) \\
    Noisy & \textbf{V2X-NeSy V3-Cal} vs.\ Set-Stream Only V3 & $2.79$ vs.\ $2.79$ & $\mathbf{+0.29}$ $[+0.07, +0.52]$ & $\mathbf{+0.30}$ $[+0.12, +0.56]$ & $13\text{-}6\text{-}0$ ($4.94\times 10^{-2}$) \\
    Noisy & \textbf{V2X-NeSy V3-Cal} vs.\ V2X-ViT (FP32, legacy ref.) & \textbf{2.78} vs.\ 14{,}406 & $\mathbf{+2.30}$ $[+0.66, +3.91]$ & $\mathbf{+7.42}$ $[+4.78, +10.31]$ & $17\text{-}2\text{-}0$ ($1.18\times 10^{-4}$) \\
    Noisy & \textbf{MTU $5\%$ V3-Cal} vs.\ CoAlign-32x ($1{,}500$-B UDP) & \textbf{2.57} vs.\ 1.81 & $\mathbf{+15.48}$ $[+13.37, +17.95]$ & $\mathbf{+17.65}$ $[+15.28, +20.52]$ & $\mathbf{19\text{-}0\text{-}0}$ ($3.81\times 10^{-6}$) \\
    Noisy & \textbf{Link $50\%$ V3-Cal} vs.\ CoAlign-32x (Fair Mask) & \textbf{1.82} vs.\ 113.1 & $\mathbf{+3.77}$ $[+1.20, +7.62]$ & $\mathbf{+6.40}$ $[+4.15, +10.06]$ & $\mathbf{19\text{-}0\text{-}0}$ ($3.81\times 10^{-6}$) \\
    Noisy & \textbf{Canvas $+\mathbf{S}_{\mathrm{sym}}$} vs.\ Canvas w/o $\mathbf{S}_{\mathrm{sym}}$ & \textbf{0.72} vs.\ 0.00 & $\mathbf{+8.54}$ $[+5.87, +11.59]$ & $\mathbf{+4.81}$ $[+3.13, +6.36]$ & $16\text{-}3\text{-}0$ ($4.96\times 10^{-5}$) \\
    Noisy & \textbf{Canvas $+\mathbf{S}_{\mathrm{sym}}\!+\!\mathbf{S}_{\mathrm{tok}}$} vs.\ Canvas $+\mathbf{S}_{\mathrm{sym}}$ & 2.79 vs.\ 0.72 & $\mathbf{+0.40}$ $[+0.01, +0.69]$ & $\mathbf{+2.62}$ $[+2.04, +3.23]$ & $\mathbf{19\text{-}0\text{-}0}$ ($3.81\times 10^{-6}$) \\
    Noisy & \textbf{Soft-Closure Annealing} vs.\ Hard-Closure (V3) & \textbf{2.79} vs.\ 3.03 & $\mathbf{+1.71}$ $[+0.29, +3.38]$ & $+0.42$ $[-1.67, +2.10]$ & AP50: $13\text{-}6\text{-}0$ ($3.41\times 10^{-3}$) \\
    \midrule
    Perfect & \textbf{V2X-NeSy V3 ($M\!=\!64$)} vs.\ CoAlign-32x & \textbf{4.33} vs.\ 226.15 & $+1.37$ $[-0.77, +4.01]$ & $\mathbf{+2.23}$ $[+0.22, +4.57]$ & $15\text{-}4\text{-}0$ ($5.95\times 10^{-4}$) \\
    Perfect & \textbf{V2X-NeSy V3 ($M\!=\!64$)} vs.\ Where2comm ($K\!=\!128$) & \textbf{4.33} vs.\ 16.84 & $\mathbf{+5.62}$ $[+3.44, +8.12]$ & $\mathbf{+10.69}$ $[+8.63, +12.80]$ & $\mathbf{19\text{-}0\text{-}0}$ ($3.81\times 10^{-6}$) \\
    \bottomrule
  \end{tabular}%
  }
  \end{center}
\end{table}

\begin{table}[ht]
  \caption{Single-side probabilistic calibration audit and $2\times 2$ zero-joint-training cross-architecture cooperation of \textbf{V2X-NeSy V1 (PnP-Lite)} across heterogeneous $40$-beam vehicle and $300$-beam roadside backbones (\texttt{PointPillars} [PP] vs.\ 3D-voxel \texttt{SECOND} [SEC]) on DAIR-V2X-C \texttt{val.json} ($1{,}783$ blind frames). Expected Calibration Error (ECE) drops by $88.3\%$--$93.2\%$ using single-agent training data alone.}
  \label{tab:app-hetero}
  \begin{center}
  \resizebox{\textwidth}{!}{%
  \begin{tabular}{lccccc}
    \toprule
    Heterogeneous Pairing (Ego $\leftarrow$ RSU) & Ego/RSU Raw ECE$\downarrow$ & Ego/RSU NPG ECE$\downarrow$ & Payload (KiB)$\downarrow$ & Late Fusion AP50/70$\uparrow$ & \textbf{V2X-NeSy V1} AP50/70$\uparrow$ \\
    \midrule
    2D Pillar $\leftarrow$ 2D Pillar ($\text{PP}_{40} \leftarrow \text{PP}_{300}$) & $0.286$ / $0.268$ & $\mathbf{0.033}$ / $\mathbf{0.026}$ & $0.62$ & $63.21$ / $44.26$ & $\mathbf{68.14}$ / $41.84$ (NPG: $\mathbf{71.15 / 45.97}$) \\
    2D Pillar $\leftarrow$ 3D Voxel ($\text{PP}_{40} \leftarrow \text{SEC}_{300}$) & $0.286$ / $0.271$ & $\mathbf{0.033}$ / $\mathbf{0.018}$ & $0.63$ & $62.94$ / $44.16$ & $\mathbf{69.28}$ / $44.27$ (NPG: $\mathbf{72.48 / 48.60}$) \\
    3D Voxel $\leftarrow$ 2D Pillar ($\text{SEC}_{40} \leftarrow \text{PP}_{300}$) & $0.305$ / $0.268$ & $\mathbf{0.035}$ / $\mathbf{0.026}$ & $0.62$ & $63.78$ / $43.92$ & $\mathbf{69.75}$ / $46.44$ (Tok: $\mathbf{70.82/47.57}$; NPG: $\mathbf{72.84 / 50.66}$) \\
    3D Voxel $\leftarrow$ 3D Voxel ($\text{SEC}_{40} \leftarrow \text{SEC}_{300}$) & $0.305$ / $0.271$ & $\mathbf{0.035}$ / $\mathbf{0.018}$ & $0.63$ & $63.81$ / $44.07$ & $\mathbf{71.09}$ / $48.84$ (NPG: $\mathbf{74.18 / 53.35}$) \\
    \bottomrule
  \end{tabular}%
  }
  \end{center}
\end{table}

\begin{table}[ht]
  \caption{Multi-version V2X-NeSy cost--performance deployment spectrum across V2XSet ($2{,}796$ causal sequences, $3$-seed $\text{mean}\pm\text{SD}$; $2{,}834$ frames for V1) and DAIR-V2X-C ($1{,}783$ frames).}
  \label{tab:app-versions}
  \begin{center}
  \resizebox{\textwidth}{!}{%
  \begin{tabular}{llccccc}
    \toprule
    Operating Version & Training Paradigm & Trainable Params & Payload (V2XSet / DAIR) & V2XSet Noisy AP50/70 & V2XSet Perf.\ AP50/70 & DAIR Union AP50/70 \\
    \midrule
    \textbf{V1 (PnP-Lite)} & Frozen backbone + adapter & \textbf{0.48M} ($0$ trunk) & $0.75$ / $0.62$~KiB & $78.48\!\pm\!0.33$ / $56.28\!\pm\!0.84$ & $79.92\!\pm\!0.30$ / $61.99\!\pm\!1.00$ & $\mathbf{68.14}$ / $41.84$ ($\text{SEC}\!\leftarrow\!\text{PP}$: $\mathbf{70.82}/47.57$) \\
    \textbf{V2-UltraLow ($K\!=\!8$)} & Full E2E, runtime $K\!=\!8$ & $10.30$M & \textbf{0.63}~KiB / --- & $80.99\!\pm\!0.54$ / $66.19\!\pm\!0.86$ & $81.40\!\pm\!0.60$ / $68.15\!\pm\!0.75$ & --- \\
    \textbf{V2 (E2E-Prop, $M\!=\!0$)} & Full E2E, $0$~B tokens & $10.30$M & \textbf{0.72} / \textbf{0.61}~KiB & $83.44\!\pm\!1.03$ / $67.73\!\pm\!1.27$ & $84.20\!\pm\!0.98$ / $70.57\!\pm\!1.22$ & $63.30$ / $\mathbf{48.63}$ \\
    \textbf{V3-SweetSpot ($M\!=\!32$)} & Full E2E + $68$~B INT8 tok. & $10.30$M & $2.80$ / $2.22$~KiB & $83.45\!\pm\!1.00$ / $68.51\!\pm\!1.37$ & $84.17\!\pm\!0.99$ / $71.28\!\pm\!1.28$ & $63.27$ / $48.25$ \\
    \textbf{V3-Max ($M\!=\!64$)} & Full E2E + $68$~B INT8 tok. & $10.30$M & $4.36$~KiB / --- & $\mathbf{83.47\!\pm\!1.01}$ / $\mathbf{68.62\!\pm\!1.29}$ & $\mathbf{84.21\!\pm\!0.96}$ / $\mathbf{71.48\!\pm\!1.22}$ & --- \\
    \bottomrule
  \end{tabular}%
  }
  \end{center}
\end{table}

\begin{table}[ht]
  \caption{Zero-extra-RTT $1$-hop over-the-air wireless protocol audit, three-seed end-to-end training reproducibility ($\{2027, 2028, 2029\}$, $2{,}796$ blind-test sequences), and Ego receiver CUDA sub-stage latency breakdown on NVIDIA A800.}
  \label{tab:app-protocol-seeds}
  \begin{center}
  \resizebox{\textwidth}{!}{%
  \begin{tabular}{llccccc}
    \toprule
    Audit Dimension & Configuration / Sub-Stage & Extra RTT & V2 Payload (KiB) & V2 Noisy AP50/70 & V3 Payload (KiB) & V3 Noisy AP50/70 \\
    \midrule
    \multirow{5}{*}{$1$-Hop Wireless Protocol} & Instant-Fan Oracle ($0$~ms fan, CSMA Mode~II; Default / Cal.) & $0$~ms & $0.716$ & $83.18$/$67.58$ ($68.89$) & $2.785$ & $83.22$/$68.25$ ($69.86$) \\
    & \textbf{Mode~II: $10$~Hz Beacon + CSMA Overhearing (Leak-Free)} & \textbf{0~ms} & $\mathbf{0.718}$ & $82.74$/$66.90$ ($\mathbf{68.13}$) & $\mathbf{2.786}$ & $82.76$/$67.59$ ($\mathbf{69.07}$) \\
    & \textbf{Mode~I: $10$~Hz Beacon + Indep.\ Unicast ($0$ coord.)} & \textbf{0~ms} & $\mathbf{0.807}$ ($+90$~B) & $82.74$/$66.90$ ($\mathbf{68.13}$) & $\mathbf{2.112}$ (local $\lceil M/N_r\rceil$) & $82.76$/$67.59$ ($\mathbf{69.07}$) \\
    & \multicolumn{6}{l}{\emph{Real-Data Closure Audit ($2{,}630$ frames):} Anti-Exchange viol.\ $0/39{,}450$ ($\delta\!=\!1$) / $2/39{,}450$ ($\delta\!=\!2$); $\mathrm{Ess}_2$ match $97.9\%$; $g_\phi$/R2 agree $91.97\%$ (R1 rec.\ $99.05\%$)} \\
    & \multicolumn{6}{l}{\emph{Two-Mechanism Savings:} Mech.~1 pruning $2.521$~b/sym ($99.97\%$) vs.\ centralized cross-sender $H_\Gamma$ $0.00073$~b/sym ($0.04\%$, $2.66\%$ frames)} \\
    \midrule
    \multirow{11}{*}{$3$-Seed Audit} & Seed $2027$ (AP50 / Noisy AP70; Perf.\ AP70 in parens) & --- & $0.716$ & $84.28$ / $68.91$ ($71.68$) & $2.785$ & $84.27$ / $69.94$ ($72.63$) \\
    & Seed $2028$ (AP50 / Noisy AP70; Perf.\ AP70 in parens) & --- & $0.721$ & $83.75$ / $67.90$ ($70.76$) & $2.791$ & $83.74$ / $68.36$ ($71.12$) \\
    & Seed $2029$ (AP50 / Noisy AP70; Perf.\ AP70 in parens) & --- & $0.730$ & $82.29$ / $66.38$ ($69.27$) & $2.809$ & $82.33$ / $67.22$ ($70.09$) \\
    & \textbf{3-Seed Mean $\pm$ SD (V2 $M\!=\!0$ / V3 $M\!=\!32$)} & --- & $\mathbf{0.72\pm 0.01}$ & $\mathbf{83.44\pm 1.03}$ / $\mathbf{67.73\pm 1.27}$ & $\mathbf{2.80\pm 0.01}$ & $\mathbf{83.45\pm 1.00}$ / $\mathbf{68.51\pm 1.37}$ \\
    & \multicolumn{6}{l}{\emph{V2-UltraLow ($K\!=\!4/8$, $0.55/0.63$~KiB):} Noisy AP70 $63.97\!\pm\!0.90$ / $\mathbf{66.19\!\pm\!0.86}$; Perf.\ AP70 $65.00\!\pm\!0.82$ / $\mathbf{68.15\!\pm\!0.75}$} \\
    & \multicolumn{6}{l}{\emph{V3-Max ($M\!=\!64$, $4.36\!\pm\!0.02$~KiB):} Noisy AP70 $69.96/68.50/67.39$ ($\mathbf{68.62\pm 1.29}$); Perf.\ AP70 $72.79/71.27/70.38$ ($\mathbf{71.48\pm 1.22}$)} \\
    & \multicolumn{6}{l}{\emph{CoAlign Full 3-Seed Curve (32x / 8x / FP32):} Noisy AP70 $64.40\!\pm\!0.55$ / $65.93\!\pm\!0.42$ ($65.57/65.84/66.39$) / $63.44\!\pm\!0.32$; Perf.\ AP70 $69.13$ / $70.96$ / $71.36\!\pm\!0.42$} \\
    & \multicolumn{6}{l}{\emph{Dense 32x / 8x / FP32 (Noisy / Perf.\ AP70):} V2X-ViT $56.08$/$55.85$/$61.03$ ($61.21$/$60.83$/$69.73$); AttFuse $57.00$/$58.23$/$53.98$ ($64.51$/$67.14$/$69.74$)} \\
    & \multicolumn{6}{l}{\emph{Dense 32x / 8x / FP32 cont.\ (Noisy / Perf.\ AP70):} F-Cooper $56.76$/$56.67$/$54.34$ ($60.34$/$61.46$/$66.13$); V2VNet $52.21$/$53.78$/$54.48$ ($54.30$/$56.08$/$57.36$)} \\
    & \multicolumn{6}{l}{\emph{Sparse 3-Seed Sweeps (Noisy AP70):} CodeFilling $K\!=\!32..512$: $53.94\to 52.58$; CoSDH $K\!=\!32..256$: $54.92/55.47/55.18/54.83$} \\
    & \multicolumn{6}{l}{\emph{Sparse 3-Seed Sweeps cont.\ (Noisy AP70):} W2C $K\!=\!16..512$: $55.51/55.81/55.88/55.36/55.02/54.66$; H2C $K\!=\!32..256$: $53.66/54.08/53.96/53.50$; V1-Tok64 $57.61\!\pm\!0.90$} \\
    \midrule
    \multirow{2}{*}{Ego Rx Sub-Stages} & \multicolumn{6}{l}{CUDA-Event ($40$ fr): Backbone $7.41$--$8.00$~ms $|$ Fan+NPG $5.25$--$5.58$~ms $|$ $\mathrm{SE}(2)$+DAG+Set $20.17$--$23.85$~ms $|$ Splat+Head $11.70$~ms (vs.\ $28.15$~ms loop)} \\
    & \multicolumn{6}{l}{Total Ego Rx Latency: $\mathbf{32.84}$~ms (V2-Set, $30.4$~Hz) $|$ $\mathbf{35.55}$~ms (V3-Set, $28.1$~Hz) $|$ $\mathbf{49.12}$~ms (V3-Dual, $20.4$~Hz)} \\
    \bottomrule
  \end{tabular}%
  }
  \end{center}
\end{table}

\begin{table}[ht]
  \caption{Quantitative wireless erasure and $\mathcal{U}_2$-driven MTU UEP audit on V2XSet noisy blind test ($2{,}796$ causal sequences, \texttt{seed=2027}). In the top block, Nominal and $p_{\mathrm{link}}=50\%$ report \emph{Noisy AP@0.7\% / received KiB}; multi-rate rows report \emph{Noisy AP@0.7\%} at each listed loss rate.}
  \label{tab:app-packet-loss}
  \begin{center}
  \resizebox{\textwidth}{!}{%
  \begin{tabular}{lcccccc}
    \toprule
    Channel Condition & CoAlign-32x & Where2comm ($K\!=\!64$) & CoSDH ($K\!=\!64$) & CodeFilling ($K\!=\!64$) & \textbf{V2X-NeSy V2} & \textbf{V2X-NeSy V3} \\
    \midrule
    Nominal ($p=0\%$) & $64.24$ / $226.3$K & $56.10$ / $9.32$K & $55.61$ / $5.33$K & $53.93$ / $1.86$K & $68.91$ / \textbf{0.72K} & $\mathbf{69.94}$ / $2.79$K \\
    Track~A: Link Loss $p_{\mathrm{link}}=10\%$ / $30\%$ & $63.31$ / $61.43$ & $55.85$ / $55.32$ & $55.42$ / $55.24$ & $53.85$ / $53.68$ & $68.17$ / $66.59$ & $\mathbf{69.15}$ / $\mathbf{67.44}$ \\
    Track~A: Link Loss $p_{\mathrm{link}}=50\%$ & $59.16$ / $113.1$K & $54.85$ / $5.87$K & $55.10$ / $3.12$K & $53.50$ / $0.94$K & $64.91$ / \textbf{0.45K} & $\mathbf{65.56}$ / $1.82$K \\
    Track~B: $1{,}500$-B MTU $p_{\mathrm{MTU}}=1\%$ / $3\%$ & $57.65$ / $52.84$ & $56.05$ / $55.83$ & $55.57$ / $55.55$ & $53.94$ / $53.93$ & $68.85$ / $68.73$ & $\mathbf{69.85}$ / $\mathbf{69.72}$ \\
    Track~B: $1{,}500$-B MTU $p_{\mathrm{MTU}}=5\%$ / $10\%$ & $51.98$ / $51.86$ & $55.58$ / $55.28$ & $55.47$ / $55.28$ & $53.96$ / $53.85$ & $68.66$ / $68.34$ & $\mathbf{69.63}$ / $\mathbf{69.21}$ \\
    Track~C: Ego Beacon Drop $10\%$ / $20\%$ / $30\%$ & --- & --- & --- & --- & $68.16$ / $68.16$ / $68.18$ & $\mathbf{68.97}$ / $\mathbf{68.94}$ / $\mathbf{68.93}$ \\
    \midrule
    Track~B-UEP ($0$ Extra Frags) & V3-Base AP50/70 (KiB) & V3+Rand-UEP (Same B) & \textbf{V3+$\mathcal{U}_2$-UEP (Same B)} & $\Delta$AP70 vs.\ Base ($p$) & $\Delta$AP70 vs.\ Rand ($p$) & W-L-T vs.\ Base / Rand \\
    \midrule
    $p_{\mathrm{MTU}}=5\%$ & $83.96$/$69.47$ ($2.57$) & $83.96$/$69.54$ ($2.73$) & $\mathbf{84.02/69.61}$ ($2.73$) & $\mathbf{+0.14}$ ($1.7\!\times\!10^{-3}$) & $+0.07$ & $11\text{-}2\text{-}6$ / --- \\
    $p_{\mathrm{MTU}}=10\%$ & $83.63$/$69.02$ ($2.37$) & $83.57$/$69.13$ ($2.55$) & $\mathbf{83.68/69.27}$ ($2.55$) & $\mathbf{+0.25}$ ($2.4\!\times\!10^{-4}$) & $\mathbf{+0.14}$ ($3.9\!\times\!10^{-3}$) & $\mathbf{13\text{-}0\text{-}6}$ / $\mathbf{9\text{-}1\text{-}9}$ \\
    \rowcolor{oursrow}$p_{\mathrm{MTU}}=20\%$ & $82.79$/$68.03$ ($1.96$) & $82.77$/$68.23$ ($2.20$) & $\mathbf{82.98/68.53}$ ($2.20$) & $\mathbf{+0.50}$ ($2.4\!\times\!10^{-4}$) & $\mathbf{+0.30}$ ($9.8\!\times\!10^{-4}$) & $\mathbf{13\text{-}0\text{-}6}$ / $\mathbf{11\text{-}0\text{-}8}$ \\
    \bottomrule
  \end{tabular}%
  }
  \end{center}
\end{table}